\documentclass[lettersize,journal]{IEEEtran}

\IEEEoverridecommandlockouts                              %

\usepackage[english]{babel}
\addto\captionsenglish{}%
\usepackage{amsmath}
\usepackage{amssymb}
\usepackage{booktabs}
\usepackage{graphicx}
\usepackage{multirow}
\usepackage{amsfonts}
\usepackage{enumerate}
\usepackage{tabularx}
\usepackage[linesnumbered,ruled,vlined]{algorithm2e}
\usepackage{bm}
\usepackage{adjustbox}
\usepackage{xcolor}
\usepackage{colortbl}
\usepackage{siunitx}
\usepackage{xurl}
\usepackage{cite}
\makeatletter
\let\NAT@parse\undefined
\makeatother
\usepackage{hyperref}
\usepackage{relsize}
\usepackage{float}
\usepackage{placeins}
\usepackage{pifont}

\title{Rotation-Aware UAV Thermal Geo-localization\\ with Uncertainty-Guided Heading Search}

\author{Jiuhong Xiao$^{1,2}$, Ning Zhang$^{3}$, Adrian Bojko$^{3}$, and Giuseppe Loianno$^{2}$
\thanks{This work has been submitted to the IEEE for possible publication. Copyright may be transferred without notice, after which this version may no longer be accessible.}
\thanks{$^{1}$The author is with New York University, New York, USA. {\tt\footnotesize email: jx1190@nyu.edu}.}
\thanks{$^{2}$The authors are with the Department of Electrical Engineering and Computer Sciences, University of California, Berkeley, CA 94720, USA. {\tt\footnotesize email: \{jiuhong.xiao, loiannog\}@berkeley.edu}.}
\thanks{$^{3}$The authors are with the Autonomous Robotics Research Center, Technology Innovation Institute, Abu Dhabi, UAE. {\tt\footnotesize email: \{ning.zhang, Adrian.Bojko\}@tii.ae}.}
}

\begin{document}
\maketitle

\begin{abstract}

Thermal geo-localization enables Unmanned Aerial Vehicles (UAVs) to navigate without a Global Navigation Satellite System (GNSS) during daytime and nighttime. Matching thermal images to a satellite crop requires heading pre-alignment and failure detection. We present RotSTHN, a rotation-aware deep homography estimator whose architecture tolerates heading errors on low-contrast, textureless terrain far beyond those covered by existing methods. We further introduce Rotation-Aware Test-Time Augmentation (RotTTA), which extends this tolerance to arbitrary headings: we define multiple candidate headings, rotate the satellite crop to each of them, keep the least uncertain match, and calibrate the rejection threshold in a data-driven manner. For failure detection, the same uncertainty rejects unreliable matches, and a $\chi^2$ test against a Kalman filter's prediction removes the remaining outliers. In replays of nine recorded flights with two different thermal cameras, during the day and at night, accepted matches have a mean error of $5.7$--$27.4$~m. When heading errors up to $\pm180^\circ$ and odometry drift up to $3\%$ are injected on four of them, and each estimate determines where the next match searches, the system localizes reliably without losing track. Under these challenging conditions, it achieves a $51$--$93\%$ lower mean error than the state-of-the-art solution at $\pm180^\circ$.

\end{abstract}

\section{Introduction}\label{sec:introduction}
Unmanned Aerial Vehicles (UAVs) are widely used for infrastructure inspection~\cite{morando2022thermal, powerline, rao2022quadformer}, search and rescue~\cite{searchrescue, vincent2023use}, object tracking and following~\cite{saviolo2023unifying, saviolo2025nova, saviolo2025hunt}, collaborative operations~\cite{li2024human, zhou2022multi}, and agriculture~\cite{info10110349, delavarpour2021technical}. They usually navigate using Global Navigation Satellite Systems (GNSS), whose signals can be jammed or degraded~\cite{review_avl}. Visual geo-localization~\cite{foundloc, zhang2025georvlf, avola2024uav, geovins, he2024aerialvl} offers an alternative: it matches onboard images against pre-existing maps, typically satellite imagery. Thermal Geo-localization (TG)~\cite{stl, STHN, xiao2025uasthn} extends this approach to night and low-light conditions by leveraging thermal imagery instead of conventional visual information.

\begin{figure}[!t]
    \centering
    \includegraphics[width=0.95\linewidth]{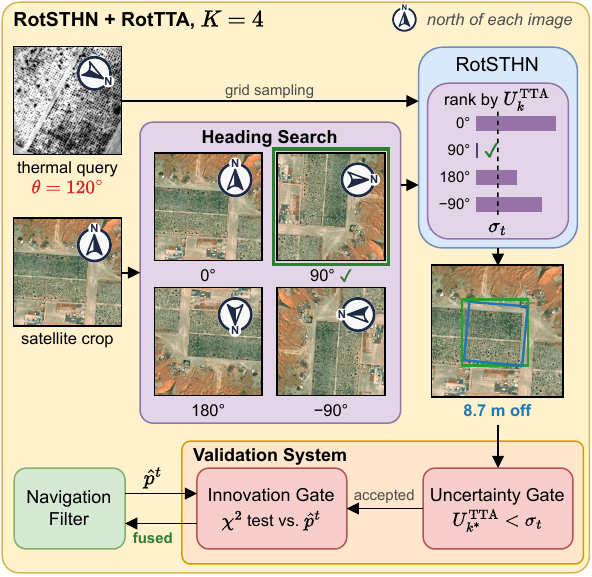} \vspace{-10pt}
    \caption{\textbf{Heading search and failure detection under a $120^\circ$ heading error.} RotTTA rotates the satellite crop to $K=4$ candidate headings, and RotSTHN keeps the least uncertain one, $90^\circ$, whose match (blue) is $8.7$~m from the ground truth (green). Before fusion, the match must pass both the uncertainty gate and a $\chi^2$ innovation gate against the navigation filter's prediction. Satellite imagery: Esri.}
    \vspace{-15pt}
    \label{fig:teaser}
\end{figure}

Image-based geo-localization commonly follows two main paradigms. Global matching~\cite{foundloc, stl, geovins, he2024aerialvl} searches the entire reference database without a position prior, which is costly and often less accurate. Local matching~\cite{STHN, xiao2025uasthn, he2024aerialvl} is limited to a capture radius $R_{\mathrm{cap}}$ around a prior position. Local matching is more efficient and more accurate, but only while two priors hold: an estimate of the current image position is within $R_{\mathrm{cap}}$ of the true one, and a heading estimate is sufficiently accurate to pre-align the thermal query with the satellite map. The position prior is initialized once, e.g., from the last GNSS fix before the denial or by global matching, and must then be maintained throughout the flight. We assume the initialization and address the two remaining problems: heading errors and the maintenance of the position prior (Fig.~\ref{fig:teaser}).

\begin{figure*}
    \centering
    \includegraphics[width=0.9\linewidth]{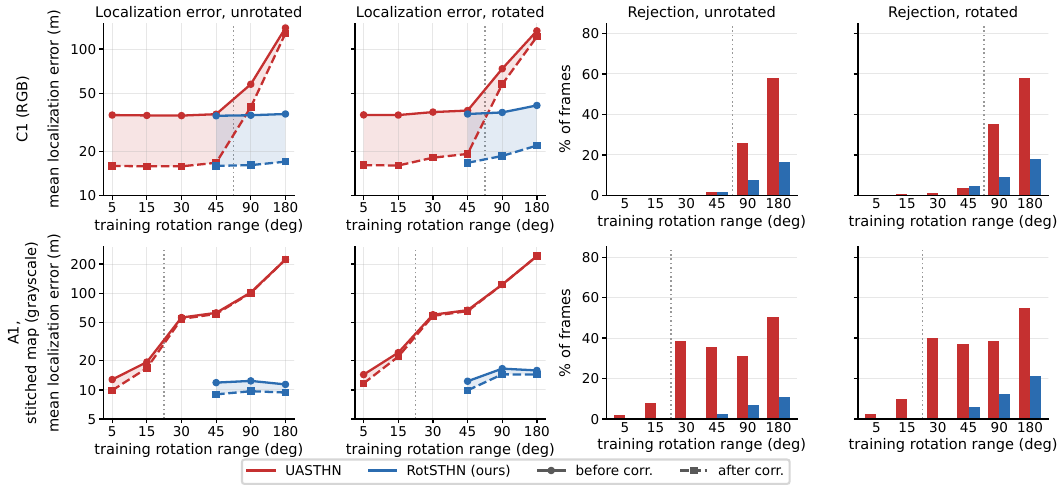}
    \vspace{-10pt}
    \caption{\textbf{Comparison between RotSTHN and the state-of-the-art homography-based baseline.} Replay of C1 against the RGB satellite basemap (top row) and of A1 against the grayscale stitched basemap (bottom row), plotted against the rotation-augmentation range used in training. Left two panels: mean localization error over the frames that pass the uncertainty gate, before and after offset correction, on a logarithmic axis with the gap between the two shaded. Right two panels: rejection rate. Results are shown for unrotated inputs and for inputs rotated within the training range. All models run without heading search ($K=1$) and reject with their own uncertainty threshold.}
    \label{rot_motivation}
    \vspace{-10pt}
\end{figure*}

For the heading prior, the state-of-the-art local TG methods, STHN~\cite{STHN} and UASTHN~\cite{xiao2025uasthn}, estimate a deep homography between the thermal image and the satellite map. Trained with little or no rotation augmentation, they depend on an accurate heading. STHN is validated only up to $\pm30^\circ$ of rotation, and UASTHN lists severe north-alignment errors of the IMU or compass among its failure cases. UASTHN also rejects a match whenever its estimated uncertainty exceeds a manually set threshold, which we call the uncertainty gate. Widening the augmentation range alone does not help: once its training range exceeds $\pm45^\circ$ ($\pm15^\circ$ on the low-contrast stitched basemap), UASTHN's error on the accepted frames exceeds $40$~m, and it rejects over $25\%$ of the frames (Fig.~\ref{rot_motivation}). We therefore design RotSTHN, whose network and training scheme make even a $\pm180^\circ$ range trainable. Still, a model trained on $\pm180^\circ$ rejects at least twice as many frames as one trained on $\pm45^\circ$. This trade-off motivates the core of our approach: a narrow-range model combined with a search over candidate headings.

Maintaining the position prior requires detecting failed matches before they reach the navigation filter. This filter, for instance a Kalman filter, propagates the UAV position with odometry, i.e., relative motion from onboard sensors, and corrects its drift with absolute fixes, normally from GNSS and in this case from geo-localization. Matching failures can persist over long distances, e.g., on low-contrast or outdated basemaps, at night, or in fog. While matches are rejected, drift accumulates and wrong matches that pass the gate pull the estimate further away, possibly beyond $R_{\mathrm{cap}}$, where the satellite crop no longer contains the true position. The Uncertainty Gate (UG) of UASTHN judges each frame alone, without the temporal context of a navigation filter. Since wider training ranges also lengthen these rejection gaps, rotation handling and failure detection have to be jointly designed.

Moreover, neither STHN nor UASTHN has been validated in extended closed-loop operation. We therefore replay recorded flights in two complementary modes. In \textit{open-loop} replay, each satellite crop is centered at the previous frame's ground-truth position, so the position estimate does not feed back into matching. This mode isolates the per-frame accuracy and rejection of the matching, since every method matches each frame from the same prior. In \textit{closed-loop} replay, the crop is centered at the navigation filter's prediction, so matching errors and drift carry over to later frames. This mode evaluates whether the fused matches keep correcting the filter state, how errors accumulate over the flight, and whether a lost track is recovered. We run closed-loop replays with $1\%$ and $3\%$ odometry drift. Because closing the loop on a real UAV under large heading errors would be unsafe, we also test it in a flight simulator by replaying a closed-loop run with heading errors that rotate the thermal image itself. In the recorded flights, calibration errors offset the matches from the GPS/IMU-derived ground truth, which we correct per flight.

In this work, we present a TG system for long-range GNSS-denied UAV flight built around local matching. The system pre-aligns each thermal image with the heading of the navigation filter, matches it against a satellite crop centered at the filter prediction and rotated to each of $K$ candidate headings, and keeps the least uncertain match. The uncertainty gate and a $\chi^2$ innovation test then validate this match before it is used for navigation. Our contributions are as follows:

\begin{itemize}
\item \textbf{RotSTHN}, a rotation-aware deep homography estimator, and its \textbf{Rotation-Aware Test-Time Augmentation (RotTTA)}. The network and rotation curriculum of RotSTHN extend reliable matching in challenging regions from the $\pm15^\circ$ of existing methods to $\pm45^\circ$ and make $\pm180^\circ$ training feasible. RotTTA rotates the satellite crop to $K$ evenly spaced candidate headings, estimates the uncertainty at each heading from a fixed grid of thermal crops, keeps the least uncertain one, and calibrates its rejection threshold in a data-driven manner. With $K=4$, a $\pm45^\circ$ model handles any heading error and rejects fewer frames than a $\pm180^\circ$ model at a similar localization error.

\item A \textbf{failure-detection mechanism} with two complementary checks: a per-frame uncertainty gate, and a $\chi^2$ innovation test~\cite{barshalom2001estimation} against the navigation filter's prediction, which adds the temporal context the gate lacks. As long rejection gaps let the estimate drift away from correct matches, the filter re-acquires the track from mutually consistent matches that fail only the innovation test.

\item An \textbf{extensive evaluation} in both open-loop and closed-loop replays. In open-loop replays on eleven flight--basemap pairs, covering two thermal cameras, two night flights, and basemaps up to about two years older than the flights, the accepted matches have a mean error of $5.7$--$27.4$~m after offset correction with a known heading. Closed-loop replays of four of these flights keep the track at a mean state error of $5.5$--$23.4$~m for heading errors up to $\pm180^\circ$ and odometry drift up to $3\%$, and at $\pm180^\circ$ their error is $51$--$93\%$ lower than with the best existing method. In closed-loop simulation, the system achieves reliable flight over $52.8$~km without GNSS, with the autopilot flying on its estimate and a mean match error of $10.1$~m.
\end{itemize}

To our knowledge, this is the first UAV TG framework whose local matching keeps the navigation filter on track under heading errors up to $\pm180^\circ$, i.e., any heading error, in closed-loop replays. We will publicly release the code and model weights after the review process is complete.

\section{Related Works}\label{sec:relatedworks}
UAV geo-localization~\cite{avola2024uav, couturier2024review} matches onboard oblique or nadir images against satellite imagery, recently with deep networks~\cite{lecun2015deep, zheng2020university, wang2022each}. Global matching retrieves the satellite tile whose global descriptor is most similar to that of the UAV image~\cite{foundloc, stl, geovins, he2024aerialvl, netvlad, keetha2023anyloc}. Its large search regions and repetitive patterns cause false positives~\cite{VPR}, which multi-frame approaches mitigate through temporal consistency~\cite{milford2012seqslam, wang2024sequence}. Local matching instead aligns UAV images with the satellite map within a bounded region around a prior location~\cite{directalign2, VGUAV5, directalign3, STHN, dhaouadi2025ortholoc}. Recent systems combine local and global matching~\cite{ye2025exploring, zhang2025georvlf} or fuse geo-localization with visual-inertial navigation~\cite{mourikis2009vision, voplusvg, directalign3, geovins, foundloc}.

For UAV TG, retrieval-based localization was introduced in~\cite{stl}, deep homography estimation in STHN~\cite{STHN}, and an uncertainty estimate for it in UASTHN~\cite{xiao2025uasthn}. To address the scarcity of paired RGB--thermal data, thermal images have been synthesized with pix2pix~\cite{pix2pix} in~\cite{stl} and with a flow-based generative model in~\cite{xiao2025thermalgen}. Learned matchers have also been adapted to thermal--visible pairs~\cite{pmlr-v155-achermann21a, tuzcuoglu2024xoftr, ren2025minima}.

Deep homography estimation regresses the displacements of the four image corners~\cite{detone2016deep}. Later work~\cite{nguyen2018unsupervised} trains it without supervision, refines it iteratively~\cite{cao2022iterative, Cao_2023_CVPR}, and extends it across modalities~\cite{zhao2021deep}. Learned matchers can also estimate their own uncertainty, e.g., for optical flow~\cite{ilg2018uncertainty}, dense correspondences~\cite{truong2021learning}, and cross-view localization~\cite{fervers2023uncertainty}. Test-time augmentation estimates uncertainty from the spread of predictions on transformed inputs~\cite{ayhan2018test, wang2019aleatoric}, and CropTTA~\cite{xiao2025uasthn} applies this idea to homography estimation.

Rotation-robust matching follows three approaches. First, hand-crafted features describe each keypoint relative to its dominant orientation~\cite{SIFT, ORB}, including for multimodal pairs~\cite{li2020rift}. Second, learned methods regress keypoint orientations~\cite{yi2016learning} or add rotation equivariance, so that rotating the input image transforms the output in a predefined way. Such equivariance has been built into convolutional layers~\cite{cohen2016group, weiler2019general} and into local features and matchers~\cite{lee2023relf, bokman2022case, bokman2024steerers}. Third, the rotation is searched at test time, without rotation-invariant features or equivariant layers, by correlating features over all orientations~\cite{shi2020where}, by matching four rotated copies of an image~\cite{dhaouadi2025ortholoc}, or by tracking the heading as a particle-filter state~\cite{aligncamera}. UAV geo-localization pipelines commonly avoid the problem by pre-aligning the query with the measured heading~\cite{ye2025exploring, STHN, xiao2025uasthn}, and therefore fail when this heading is wrong. RotSTHN keeps this pre-alignment and tolerates its errors with such a search. It can be trained over a wide rotation range with a curriculum, and RotTTA selects among $K$ rotated satellite crops by their uncertainty rather than by the number of matches as in~\cite{dhaouadi2025ortholoc}, so that with $K=4$, a model trained on only $\pm45^\circ$, whose uncertainty discriminates better, covers any heading error with fewer rejected frames than a model trained on $\pm180^\circ$ when considering a similar localization error.

\section{Preliminaries}\label{sec:prelim}

\begin{figure}
    \centering
    \includegraphics[width=\linewidth]{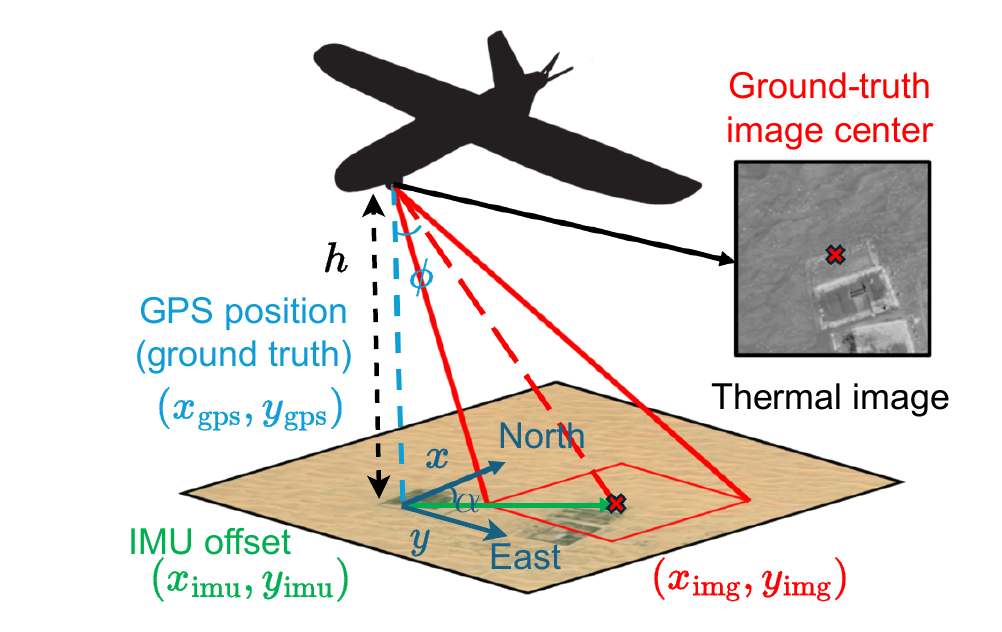} \vspace{-15pt}
    \caption{\textbf{Relationship between the GPS position (ground truth), the IMU offset, and the image center}, assuming locally planar ground.}
    \label{imu_offset}
    \vspace{-10pt}
\end{figure}

Figure~\ref{imu_offset} shows the geometry of image-based localization on a UAV. We assume that the ground is planar within the region used for matching, as is common for UAV-to-map registration from high altitude~\cite{STHN, xiao2025uasthn, kinnari2021gnss}, where the elevation differences within this region are small compared with the flight height. Let $p_\mathrm{gps} = (x_\mathrm{gps}, y_\mathrm{gps})$ be the GPS-derived UAV position in the world frame, used as ground truth, $p_\mathrm{img} = (x_\mathrm{img}, y_\mathrm{img})$ the ground projection of the image center, and $h$ the flight height above ground. Let $\phi$ be the off-nadir angle of the camera's optical axis and $\alpha$ the azimuth of its tilt, measured from North ($x$) toward East ($y$). Under the planar-ground assumption, the attitude induces a lateral offset between the UAV position and the image center, the IMU offset
\begin{align}
x_\mathrm{imu} &= h \tan\phi \cos\alpha, \\
y_\mathrm{imu} &= h \tan\phi \sin\alpha, \\
p_\mathrm{img} &= p_\mathrm{gps} + (x_\mathrm{imu}, y_\mathrm{imu}).
\end{align}
The height $h$ and the angles $\phi$ and $\alpha$ come from the onboard altitude and attitude estimates. In GNSS-denied flight, the matcher predicts the image center $p_\mathrm{pred} = (x_\mathrm{pred}, y_\mathrm{pred})$, and the UAV position is recovered as $p_\mathrm{pred} - (x_\mathrm{imu}, y_\mathrm{imu})$.

Local matching aligns a thermal image $I_\mathrm{T}$ of $W_\mathrm{T} \times W_\mathrm{T}$ pixels with a satellite crop $I_\mathrm{S}$ of $W_\mathrm{S} \times W_\mathrm{S}$ pixels centered at the current position estimate, both at the same Ground Sample Distance (GSD). The capture radius $R_\mathrm{cap} = (W_\mathrm{S} - W_\mathrm{T})/2$ is the largest offset between the thermal-image center and the crop center used during training. Up to this offset, an unrotated thermal image lies entirely inside the crop. A deep homography estimator resizes both images to a $W_\mathrm{R} \times W_\mathrm{R}$ network input and predicts the positions $\hat{\mathbf{c}} \in \mathbb{R}^{4 \times 2}$ in $I_\mathrm{S}$ of the four corners $\mathbf{c}_\mathrm{T}$ of $I_\mathrm{T}$, a four-point parameterization of the homography $H$ from $I_\mathrm{T}$ to $I_\mathrm{S}$~\cite{detone2016deep}. The Direct Linear Transform (DLT) recovers $H$ from these four correspondences. The predicted position is the thermal-image center $\mathbf{x}_\mathrm{c} = (W_\mathrm{T}/2, W_\mathrm{T}/2)$ mapped through $H$
\begin{equation}
    H = \mathrm{DLT}(\mathbf{c}_\mathrm{T}, \hat{\mathbf{c}}), \qquad
    \begin{bmatrix} p_\mathrm{pred} \\ 1 \end{bmatrix} \simeq H \begin{bmatrix} \mathbf{x}_\mathrm{c} \\ 1 \end{bmatrix},
    \label{eq:homography}
\end{equation}
where $\simeq$ denotes equality up to scale. $H$ maps $\mathbf{x}_\mathrm{c}$ from pixels of $I_\mathrm{T}$ to pixels of $I_\mathrm{S}$, and the known position of the crop then converts $p_\mathrm{pred}$ into the world frame. For thermal images, STHN~\cite{STHN} estimates $H$ in two stages, and UASTHN~\cite{xiao2025uasthn} adds an uncertainty estimate, namely CropTTA. Like IHN~\cite{cao2022iterative}, both refine the corners over iterations $i = 1, \dots, n$, $\hat{\mathbf{c}}_{i} = \hat{\mathbf{c}}_{i-1} + \Delta\mathbf{c}_{i}$, and are trained with the sequence loss, weighted by a decay factor $\gamma$, against the ground-truth corners $\mathbf{c}$
\begin{equation}
    \mathcal{L}_\mathrm{seq}(I_\mathrm{T}) = \sum_{i=1}^{n} \gamma^{\,n-i} \big\lVert \hat{\mathbf{c}}_{i} - \mathbf{c} \big\rVert_1, \quad 0 < \gamma < 1.
    \label{eq:seq}
\end{equation}
CropTTA~\cite{xiao2025uasthn} estimates the uncertainty of this prediction from $N$ thermal inputs: $I_\mathrm{T}^{(1)} = I_\mathrm{T}$ and $N-1$ crops of it, each $W_\mathrm{T} - o_c$ pixels wide, where $o_c$ is the crop offset
\begin{equation}
    I_\mathrm{T}^{(m)}(\mathbf{x}) = I_\mathrm{T}\big(\mathbf{x} + \mathbf{o}^{(m)}\big), \quad \mathbf{x} \in [0, W_\mathrm{T} - o_c)^2,
    \label{eq:crop}
\end{equation}
for $m = 2, \dots, N$, with each offset $\mathbf{o}^{(m)}$ sampled uniformly from $[0, o_c)^2$ (random sampling). The corners predicted for each crop give a homography $H^{(m)}$ by Eq.~\eqref{eq:homography}. Mapping the corners of the full image, at $\mathbf{c}_\mathrm{T} - \mathbf{o}^{(m)}$ in the coordinates of the crop, through $H^{(m)}$ gives one prediction $\hat{\mathbf{c}}^{(m)}$ of $\hat{\mathbf{c}}$ per input, with $\mathbf{o}^{(1)} = \mathbf{0}$. The uncertainty is the smallest standard deviation over the $N$ predictions among the eight corner coordinates $\hat{c}_j$
\begin{equation}
    U^\mathrm{TTA} = \min_{j = 1, \dots, 8} \ \operatorname{std}_{m = 1, \dots, N} \big(\hat{c}^{(m)}_j\big),
    \label{eq:utta}
\end{equation}
where $\hat{c}^{(m)}_j$ is in pixels of the network input, i.e., in units of $W_\mathrm{S}/W_\mathrm{R}$ pixels of $I_\mathrm{S}$. The Uncertainty Gate (UG), which rejects a frame if $U^\mathrm{TTA} \geq \sigma_t$, therefore rejects it only if every coordinate scatters, as in~\cite{xiao2025uasthn}. The prediction for the uncropped image is the match.

\section{Methodology}\label{sec:methodology}
\begin{figure*}
    \centering
    \includegraphics[width=\linewidth]{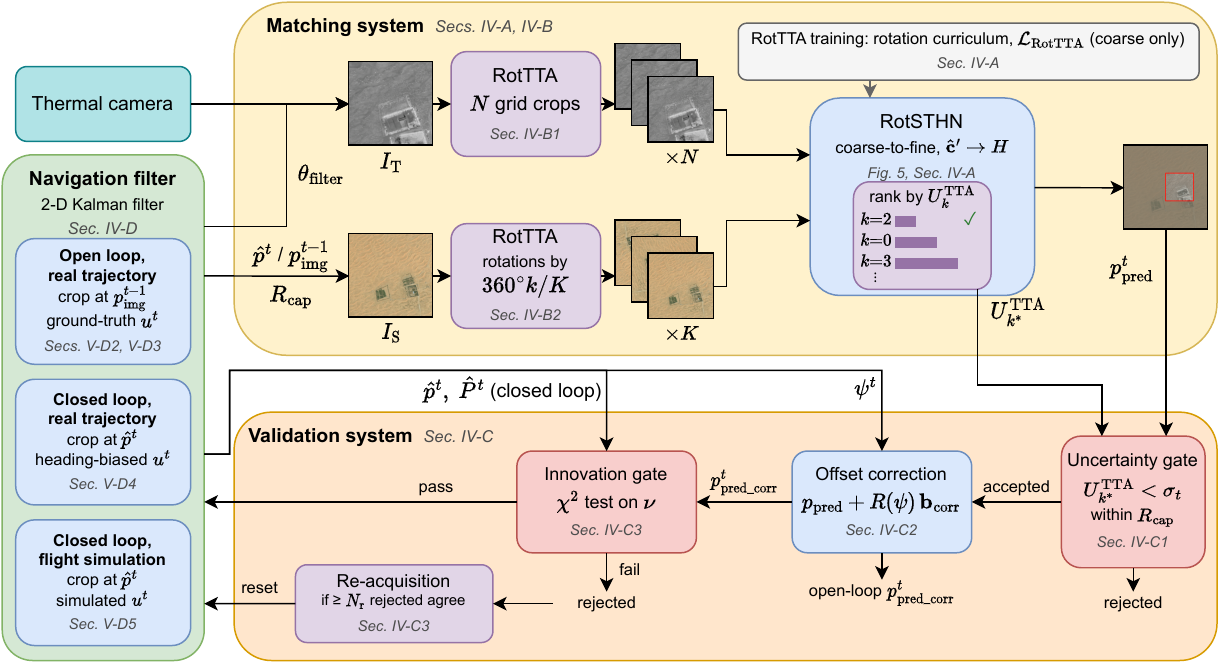}\vspace{-10pt}
    \caption{\textbf{System overview.} The satellite crop $I_\mathrm{S}$ is centered at the filter prediction $\hat{p}^{t}$ in closed loop and at the ground truth of the previous frame $p^{t-1}_\mathrm{img}$ in open loop, so only the closed loop feeds the estimate back into matching. The thermal image $I_\mathrm{T}$ is pre-aligned with the filter heading $\theta_\mathrm{filter}$. In the matching system, RotTTA crops $I_\mathrm{T}$ on a grid of $N$ crops and rotates $I_\mathrm{S}$ to each of $K$ candidate headings, and RotSTHN keeps the candidate $k^*$ with the lowest uncertainty $U^\mathrm{TTA}_{k}$ and refines it. In the validation system, a match must lie within the capture radius and pass the uncertainty gate. After the optional offset correction, it must pass the innovation gate, a $\chi^2$ test on its innovation $\nu^{t}$ with respect to $\hat{p}^{t}$, before the navigation filter fuses it. Re-acquisition resets the filter when at least $N_\mathrm{r}$ rejected matches agree. The navigation filter differs between the evaluation settings.}
    \vspace{-10pt}
    \label{framework}
\end{figure*}

\begin{figure*}[t]
    \centering
    \includegraphics[width=\textwidth]{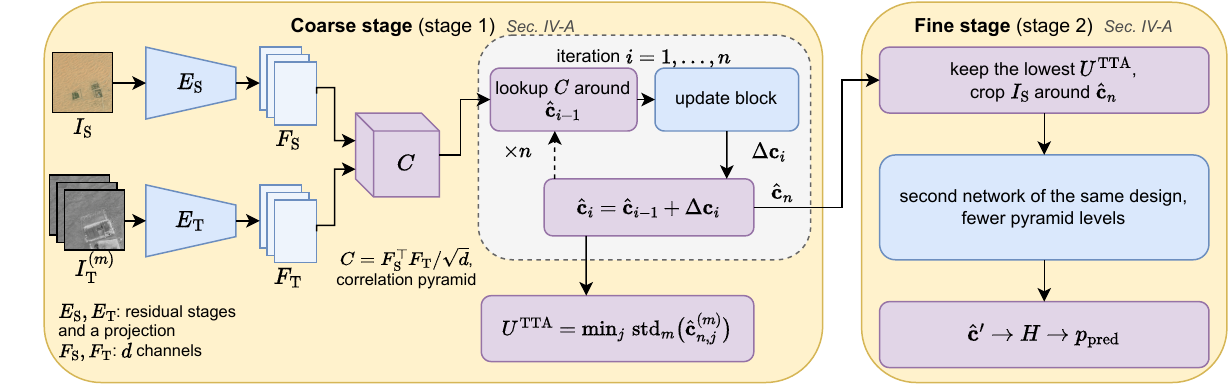}\vspace{-15pt}
    \caption{\textbf{RotSTHN.} Coarse stage: separate encoders $E_\mathrm{S}$ and $E_\mathrm{T}$ with output dimension $d$, the correlation pyramid $C$ of their features, and $n$ iterations of the update block, each regressing a corner displacement $\Delta\mathbf{c}_i$. The uncertainty $U^\mathrm{TTA}$ (Eq.~\eqref{eq:utta}) is computed over the $N$ thermal inputs $I_\mathrm{T}^{(m)}$ of RotTTA, where $m=1$ is the uncropped image. With $K>1$ candidate headings, only the candidate with the lowest $U^\mathrm{TTA}$ goes on to the fine stage. Fine stage: the satellite map is re-cropped around the coarse corners, and a second network of the same design with fewer pyramid levels refines them to $\hat{\mathbf{c}}'$.}
    \label{fig:network}
    \vspace{-15pt}
\end{figure*}

\subsection{RotSTHN System, Architecture, and Training}\label{sec:overview}
Figure~\ref{framework} shows the system. Existing methods~\cite{STHN, xiao2025uasthn} match each pre-aligned thermal image on its own against a crop around a given prior, at most gating it by its own uncertainty, and thus assume that the prior and the heading used for pre-alignment are correct. Our system does not make this assumption. In our system, the satellite crop is centered at the prediction of the navigation filter, and the thermal image is pre-aligned with the filter heading $\theta_\mathrm{filter}$, so the next match inherits any error of the filter in position or heading and must tolerate it to correct the filter once fused. Its matching system searches over the heading: RotTTA crops the thermal image on a fixed grid and rotates the satellite crop to candidate headings, and RotSTHN estimates the homography and its uncertainty (see Section~\ref{sec:rot_ue}). Its validation system checks each match in layers before the navigation filter fuses it. The uncertainty gate tests the match on its own, the innovation gate tests it against the filter prediction after the optional offset correction, and re-acquisition restores the track when the filter itself is inaccurate.

RotSTHN is a rotation-aware deep homography estimator with two stages, since a single stage cannot provide both range and precision (Fig.~\ref{fig:network}). To find the query anywhere within $R_\mathrm{cap}$, the coarse stage (stage~1) takes the whole satellite crop, which is $W_\mathrm{S}/W_\mathrm{T}$ times as wide as the thermal image. Because both images are resized to the same network input, its satellite input is $W_\mathrm{S}/W_\mathrm{T}$ times coarser than the thermal one, which limits its precision. The fine stage (stage~2) removes this scale gap: it re-crops the satellite map around the coarse corners, so that both inputs have about the same scale, and refines the corners.

Since the coarse stage runs on all $N$ thermal inputs at multiple candidate headings, RotSTHN must stay accurate across modalities at a low cost per pass. For the accuracy, each stage uses separate encoders $E_\mathrm{S}$ and $E_\mathrm{T}$ (Fig.~\ref{fig:network}), each a stack of residual stages with a projection to $d$ channels, so that each adapts to its own modality at no extra cost per pass (improvement demonstrated in Section~\ref{sec:abl_modules}), whereas STHN and UASTHN map both modalities with the same weights. The features $F_\mathrm{S}$ and $F_\mathrm{T}$ are correlated into a pyramid $C$, scaled by $1/\sqrt{d}$. In each of $n$ iterations, a widened update block of IHN~\cite{cao2022iterative} looks up $C$ in a window around each feature-grid point warped by the current corners $\hat{\mathbf{c}}_{i-1}$ and regresses the update $\Delta\mathbf{c}_i$. For the cost, the features are coarser and there are fewer iterations than in STHN and UASTHN. The fine stage is a second network of the same design with fewer pyramid levels, and its refined corners $\hat{\mathbf{c}}'$ give $H$ and $p_\mathrm{pred}$ by Eq.~\eqref{eq:homography}. Section~\ref{sec:abl_modules} ablates most of these choices.

The training of RotSTHN, which is a part of our RotTTA strategy (Section~\ref{sec:rot_ue}), differs from that of STHN and UASTHN in two parts. First, RotSTHN trains both stages with a rotation curriculum~\cite{bengio2009curriculum}: the training rotation range rises from $0$ to $\theta^{\max}_{\mathrm{train}}$ over the first $T_\mathrm{c}$ steps, updated once per epoch, whereas UASTHN trains on the full range from the first step. Without the curriculum, training at $\pm180^\circ$ does not converge (Fig.~\ref{fig:abl_onestage}). Second, RotSTHN trains stage~1 with the RotTTA loss, since both the uncertainty and the heading search rest on its predictions. The loss ${\mathcal{L}_\mathrm{RotTTA} = \sum_{m=1}^{N} \mathcal{L}_\mathrm{seq}(I_\mathrm{T}^{(m)})}$ sums Eq.~\eqref{eq:seq} over the $N$ thermal inputs of random sampling, comparing the prediction $\hat{\mathbf{c}}^{(m)}$ of $\hat{\mathbf{c}}$ from each input with the ground truth under the training rotation, so that the crops of a matchable image are consistent with each other. STHN instead fine-tunes both stages jointly after training stage~1~\cite{STHN}, and UASTHN adds the CropTTA loss only in this fine-tuning~\cite{xiao2025uasthn}. RotSTHN then trains stage~2 with Eq.~\eqref{eq:seq} considering the uncropped image alone, with stage~1 frozen by default or fine-tuned with its own losses. In both cases, stage~2 does not enable any gradient to flow to stage~1 and therefore does not shape the uncertainty. Without the RotTTA loss, the uncertainty is less effective at distinguishing foggy frames from clear ones, as demonstrated in Section~\ref{sec:calib}.

\subsection{Rotation-Aware Test-Time Augmentation}\label{sec:rot_ue}

RotTTA, the rotation-aware test-time augmentation of RotSTHN, estimates the uncertainty of a match from the spread of the predictions over thermal crops, makes this uncertainty reliable under rotation, and uses it to select the heading as well as to reject matches. Beyond its training, RotTTA differs from existing methods in three parts, all acting at inference time: 1) a fixed grid of thermal crops at deployment, 2) a search over candidate headings by rotating the satellite crop, and 3) a rejection threshold calibrated for each model and number of candidate headings. We describe each component below.

\begin{figure}
    \centering
    \includegraphics[width=0.9\linewidth]{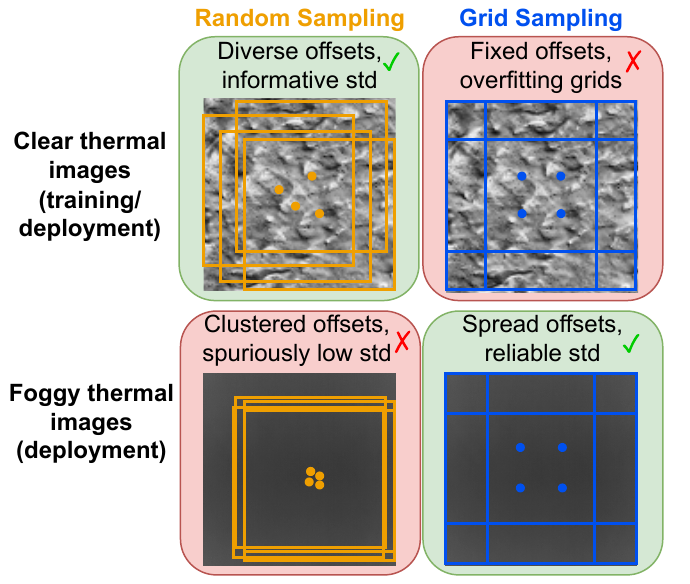}\vspace{-10pt}
    \caption{\textbf{Random and grid sampling.} Random sampling is used in training and grid sampling in RotTTA. Columns: sampling strategy. Rows: clear thermal images (training and deployment) and foggy images (deployment). Boxes mark the cropped regions and circles their centers. Both strategies also include the uncropped image, giving $N = 5$ inputs.}
    \label{sampling}
    \vspace{-15pt}
\end{figure}

\subsubsection{Grid Sampling for Deployment}\label{sec:grid}

During training, we employ random sampling, which has been reported to outperform grid sampling~\cite{xiao2025uasthn} because a network trained on a fixed grid overfits to its positions. At deployment, however, random sampling has two drawbacks. First, random crops of a hard-to-match image (e.g., a foggy or textureless image) may happen to fall close together and yield mutually consistent estimates, resulting in a spuriously low spread. Second, the estimated uncertainty can vary across repeated samples of the same frame, therefore generating inconsistent estimates. RotTTA therefore uses grid sampling and takes the four corner crops of $I_\mathrm{T}$, each containing one corner of the image: $\mathbf{o}^{(m)} \in \{(0, 0), (o_c, 0), (0, o_c), (o_c, o_c)\}$ for $m = 2, \dots, N$. These crops are always $o_c$ apart (Fig.~\ref{sampling}), and with the uncropped image, $N = 5$. Grid sampling thus avoids both drawbacks, ensuring that the spread reflects the image content rather than random crop selection.

\subsubsection{Heading Search}\label{sec:search}

At deployment, RotTTA handles a heading error beyond the training range by extending test-time augmentation~\cite{ayhan2018test} from crops to rotations of the satellite crop. It ranks the candidate headings by the uncertainty of the estimator itself. It rotates the satellite crop about its center by each of $K$ evenly spaced candidate headings $\theta_k = 360^\circ k/K$, $k = 0, \dots, K-1$, wrapped to $(-180^\circ, 180^\circ]$, runs the coarse stage with the $N$ thermal inputs on every rotated crop $I_\mathrm{S}^{(k)}$, and keeps the least uncertain candidate
\begin{equation}
    k^* = \operatorname*{arg\,min}_{k} U^\mathrm{TTA}_k, \qquad \hat{\mathbf{c}}' = \mathcal{R}_{\theta_{k^*}}^{-1}\big(\hat{\mathbf{c}}'^{(k^*)}\big),
    \label{eq:search}
\end{equation}
where $U^\mathrm{TTA}_k$ is Eq.~\eqref{eq:utta} on $I_\mathrm{S}^{(k)}$. Only candidate $k^*$ is refined by the fine stage, and the inverse rotation $\mathcal{R}_{\theta_{k^*}}^{-1}$ maps its refined corners $\hat{\mathbf{c}}'^{(k^*)}$ back into the unrotated crop.

The search succeeds under two conditions. First, the nearest candidate must lie within the training range. Its residual heading error is at most $180^\circ/K$, so this holds when $K \geq 180^\circ/\theta^{\max}_{\mathrm{train}}$. Second, the uncertainty must rank this candidate lowest. This usually holds, because the predictions of the $N$ crops are consistent within the training range and scatter beyond it. For $K \in \{1, 2, 4\}$, the rotations are multiples of $90^\circ$ and need no interpolation.

\subsubsection{Data-Driven Rejection Threshold Calibration}\label{sec:rejection}

\begin{figure}
    \centering
    \includegraphics[width=\linewidth]{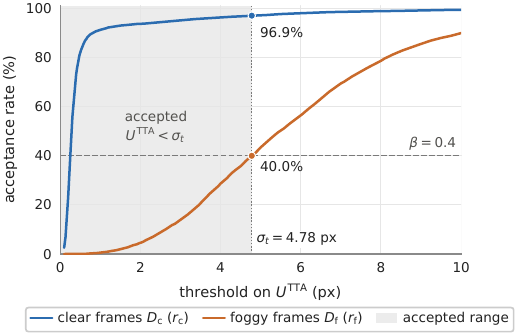}\vspace{-15pt}
    \caption{\textbf{Rejection threshold calibration} on real flight data. Acceptance rates of clear frames ($r_\mathrm{c}$, $D_\mathrm{c}$) and foggy frames ($r_\mathrm{f}$, $D_\mathrm{f}$) versus the threshold on $U^\mathrm{TTA}$, for RotSTHN trained on $\pm45^\circ$ ($K=1$), on A1 with the stitched basemap, under the single-frame protocol. With $\beta = 0.4$, $\sigma_t = 4.78$~px, which accepts $96.9\%$ of the clear frames.}
    \label{rejection}
    \vspace{-5pt}
\end{figure}

Before deployment, RotTTA calibrates the threshold $\sigma_t$ of the uncertainty gate only once for each model and each $K$, on a single trajectory, and then uses it unchanged on other trajectories and test flights unless stated otherwise. The scale of the uncertainty differs between models, and the heading search shifts it with $K$. Because the search selects the candidate with the lowest $U^\mathrm{TTA}$, it reduces uncertainty for clear and unmatchable inputs alike. Consequently, at a fixed threshold, an increasing number of incorrect matches may pass as $K$ grows. Calibration uses foggy thermal images $D_\mathrm{f}$ (Fig.~\ref{sampling}) as low-quality inputs and clear ones $D_\mathrm{c}$ as high-quality inputs, matched against the same satellite crops so that only the thermal input differs. With $r_\mathrm{f}(s)$ and $r_\mathrm{c}(s)$ the fractions of $D_\mathrm{f}$ and $D_\mathrm{c}$ accepted at threshold $s$ (Fig.~\ref{rejection}), i.e., with $U^\mathrm{TTA} < s$, the threshold $\sigma_t$ is the largest $s$ that accepts at most a fraction $\beta$ of the foggy images
\begin{equation}
    \sigma_t = \max\{\, s : r_\mathrm{f}(s) \leq \beta \,\}.
    \label{eq:calib}
\end{equation}
Set on the foggy images alone, $\sigma_t$ directly bounds how often low-quality inputs are accepted. The cost is the fraction $1 - r_\mathrm{c}(\sigma_t)$ of clear images that it also rejects (Section~\ref{sec:calib}).

\subsection{Match Validation}\label{sec:validation}

\subsubsection{Uncertainty Gate}\label{sec:ugate}

The uncertainty gate rejects a frame if the uncertainty $U^\mathrm{TTA}_{k^*}$ of the kept heading candidate (Eq.~\eqref{eq:search}) reaches the calibrated threshold $\sigma_t$, or if its predicted center lies farther than $R_\mathrm{cap}$ from the crop center.

\begin{figure}[t]
    \centering
    \includegraphics[width=\linewidth]{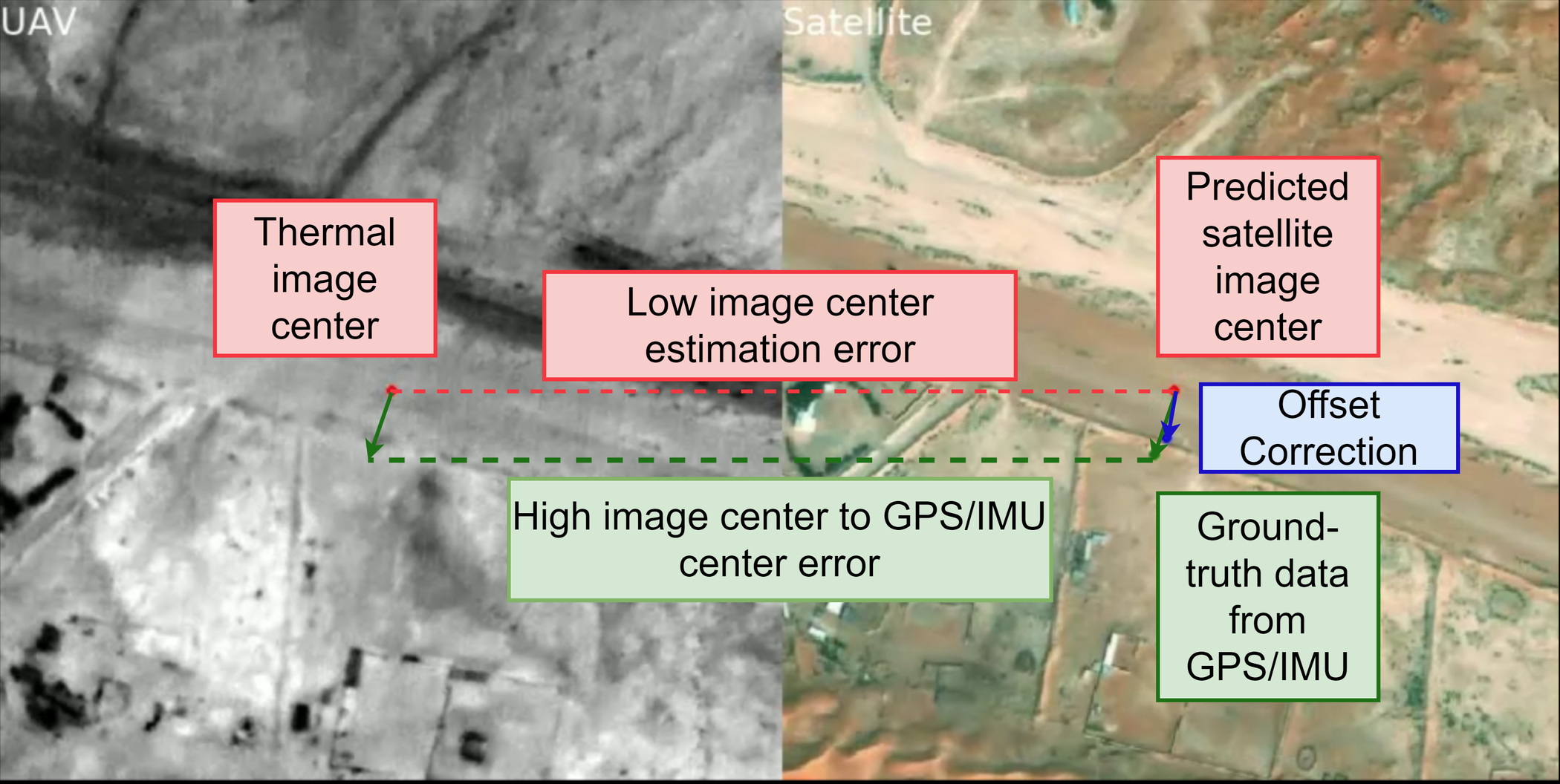}\vspace{-15pt}
    \caption{\textbf{Offset correction, illustrated on one frame.} The predicted image center $p^{t}_{\mathrm{pred}}$ (red) is offset from the GPS/IMU ground-truth image center $p^{t}_{\mathrm{img}}$ (green). The offset correction adds the translation $R(\psi^{t})\,\mathbf{b}_{\mathrm{corr}}$ (blue arrow), with $\mathbf{b}_{\mathrm{corr}}$ fitted once per flight, basemap, and input, which gives the corrected prediction $p^{t}_{\mathrm{pred\_corr}}$.}
    \vspace{-15pt}
    \label{offset_correction}
\end{figure}

\subsubsection{Offset Correction}\label{sec:offset}

The ground truth of the recorded flights has calibration errors between the thermal camera and the GPS/IMU unit, which offset the prediction $p^{t}_{\mathrm{pred}}$ at frame $t$ from the ground-truth image center $p^{t}_{\mathrm{img}}$ (Fig.~\ref{offset_correction}). The offset is fixed relative to the direction of travel, differs between flights, and does not grow with ground speed. We therefore treat it as a per-flight calibration offset rather than a time offset, and in the replays we correct each match by a single translation $\mathbf{b}_{\mathrm{corr}}$ in the frame of the direction of travel before it reaches the filter
\begin{equation}
    \label{eq:corr}
p^{t}_{\mathrm{pred\_corr}} = p^{t}_{\mathrm{pred}} + R(\psi^{t})\, \mathbf{b}_{\mathrm{corr}},
\end{equation}
where $R(\psi^{t})$ is the rotation by the direction of travel $\psi^{t}$. Because the offset belongs to the flight rather than to the matcher, $\mathbf{b}_{\mathrm{corr}}$ is fitted once per flight, basemap, and input (RGB or grayscale) and shared by every method with that input. The fit uses the matches of a reference model that pass the uncertainty gate at the start of the cruise segment, before the evaluated frames
\begin{equation}
    \label{eq:tcorr}
\mathbf{b}_{\mathrm{corr}} = \arg\min_{\mathbf{b}} \sum_{t} \bigl\lVert p^{t}_{\mathrm{img}} - p^{t}_{\mathrm{pred}} - R(\psi^{t})\, \mathbf{b} \bigr\rVert^{2},
\end{equation}
which, since $R(\psi^{t})$ is orthogonal, has the closed-form solution $\mathbf{b}_{\mathrm{corr}} = \frac{1}{T}\sum_{t} R(\psi^{t})^{\top}(p^{t}_{\mathrm{img}} - p^{t}_{\mathrm{pred}})$ over the $T$ fitting frames. In the flight simulation, we assume a small calibration error and apply no correction.

\subsubsection{Innovation Gate and Re-acquisition}\label{sec:gate}

A confident but wrong match (e.g., at a heading off by about $180^\circ$) can pass the uncertainty gate. The innovation gate therefore tests each match that passes against the prediction $\hat{p}^{t}$ of the navigation filter and its covariance $\hat{P}^{t}$. The match enters the filter as the measurement $z^{t} = p^{t}_{\mathrm{pred\_corr}}$, since the filter tracks the image center, and it is fused only if its innovation $\nu^{t} = z^{t} - \hat{p}^{t}$ passes the standard $\chi^2$ test~\cite{barshalom2001estimation}
\begin{equation}
    \label{eq:gate}
    (\nu^{t})^{\top} \bigl(\hat{P}^{t} + \sigma_{\mathrm{m}}^{2} \mathbf{I}\bigr)^{-1} \nu^{t} \leq \chi^{2}_{2,\,1-\epsilon},
\end{equation}
where $\sigma_{\mathrm{m}}^{2} \mathbf{I}$ is the covariance of a match and $\epsilon$ is the probability that the test rejects a correct match.

The innovation gate has its own failure mode. Once wrong matches or drifting odometry have pulled the prediction off, it also rejects correct matches, and the filter cannot recover by itself. Re-acquisition therefore keeps the matches of the last $T_\mathrm{r}$ frames that passed the uncertainty gate but failed the innovation gate. It resets the estimate when at least $N_\mathrm{r}$ of them lie within $d_\mathrm{r}$ of one of them and they outnumber the matches fused in that window, so that a single confident wrong match cannot trigger a reset. The estimate then moves by their median innovation, and its covariance is reset to $\sigma_{\mathrm{m}}^{2} \mathbf{I}$.

\subsection{Navigation Filter}\label{sec:fusion}

Local matching needs a position prior within $R_\mathrm{cap}$ in every frame. Neither the matches, which may be rejected over extended periods, nor the drifting odometry can independently maintain this prior. Therefore, the navigation filter fuses both sources of information. In closed-loop replay, a linear Kalman filter tracks the 2-D image center. Each frame predicts $\hat{p}^{t} = p^{t-1} + u^{t}$ and $\hat{P}^{t} = P^{t-1} + \sigma_{q}^{2}\mathbf{I}$ with the odometry $u^{t}$ and the process noise $\sigma_{q}$. A match that passes the gates updates $p^{t}$ and $P^{t}$ with the match noise $\sigma_{\mathrm{m}}$. Otherwise, it performs a prediction step only. During replay, odometry $u^{t}$ is computed as the displacement between consecutive ground-truth image centers, $p^{t-1}_{\mathrm{img}}$ and $p^{t}_{\mathrm{img}}$. To emulate odometry drift, this displacement is rotated by a constant heading bias, whose effect accumulates over time. The state starts at the last ground-truth image center before the evaluated span with $P^{0} = \sigma_{\mathrm{m}}^{2} \mathbf{I}$. All filter parameters are the same for every sequence and method.

In open-loop replay, the satellite crop follows the ground-truth position rather than the filter estimate. Consequently, the innovation gate would evaluate matches against the ground truth itself. We therefore run no navigation filter, and thus neither innovation gating nor re-acquisition.
In both replay modes, $\theta_{\mathrm{filter}}$ is set to the recorded heading plus the injected heading error. This perturbation affects neither $u^{t}$ nor $\psi^{t}$.
In the flight simulation, $u^{t}$ is instead the displacement of the simulated onboard estimate, which the 2-D Kalman filter closely tracks.

\section{Experimental Setup}\label{sec:experiment_setting}
\subsection{Platform Setup}
The recorded flights use a fixed-wing UAV with a body-fixed, nadir-pointing thermal camera, a GPS/IMU module for the ground truth, and an NVIDIA Jetson AGX Orin 32\,GB for onboard computing. We test two Long-Wave Infrared (LWIR) cameras, the Boson+\footnote{\url{https://oem.flir.com/products/boson-plus/}} and the Coin612\footnote{\url{https://www.gst-ir.net/products/uncooled-thermal-modules/coin-series-wlp+asic-uncooled-thermal-modules/coin612.html}}, both $640\times512$ and \SIrange[range-phrase=--, range-units=single]{8}{14}{\micro\metre}. Each converts its raw 16-bit data to 8 bits on board with its built-in Automatic Gain Control (AGC) at default parameters, and the frames are resampled to about 1~m/px.
 
\subsection{Training Data and Test Sequences}\label{sec:eval_seq}
For satellite reference maps, we use ESRI World Imagery\footnote{\url{https://www.esri.com/en-us/home}} at \SI{1}{m/px}, so localization errors in pixels and meters coincide.

The real thermal training maps are the Bosonplus-day dataset of~\cite{xiao2025thermalgen} and our Coin612-day dataset, both orthomosaics of GPS-tagged thermal frames reconstructed with Agisoft Metashape\footnote{\url{https://www.agisoft.com/}} and aligned with the satellite imagery. They are complemented by synthetic thermal maps of the same regions, generated from the satellite imagery with the generative models of~\cite{stl, xiao2025thermalgen}, which also cover most of the real areas (Table~\ref{dataset}).
 
\begin{table}
    \centering
    \caption{\textbf{Training datasets.} Real thermal datasets (day: daytime collection), part of which is held out for validation, and synthetic ones (syn), used for training only. Area: annotated map regions, including the validation part. Year: of the thermal flights. \# Regions: distinct geographic sites.}\label{dataset}
    \resizebox{\linewidth}{!}{
    \begin{tabular}{lcccc}
        \toprule
        \textbf{Dataset Name} & \textbf{Area} & \textbf{Thermal Sensor} & \textbf{Year} & \textbf{\# Regions}\\
        \midrule
        Bosonplus-day~\cite{xiao2025thermalgen} & \SI{85}{km^2} & Boson+ & 2024 & 3\\
        Coin612-day & \SI{114}{km^2} & Coin612 & 2025 & 2\\
        Bosonplus-day-syn & \SI{525}{km^2} & Boson+ & -- & 3\\
        Coin612-day-syn & \SI{525}{km^2} & Coin612 & -- & 3\\
        \bottomrule
    \end{tabular}}
    \vspace{-10pt}
\end{table}
 
The test sequences replay nine recorded flights ($555$~km, $140$k raw thermal frames, $30$k of them at a new GPS fix) against the satellite basemaps of Table~\ref{offline_seq}, as RGB or grayscale input. In the two stitched rows, the basemap is instead an orthomosaic of frames from a grayscale camera, recorded on a separate fixed-wing UAV flight in September 2025, reconstructed with Agisoft Metashape from their GPS tags, resampled to \SI{1}{m/px} and stitched into the older satellite basemap. In regions B and C, the basemap is about $12$--$24$ months older than the flight, so these sequences test cross-modal matching and temporal change together. In Region A, the gap is at most nine months. Each sequence is evaluated on its cruise segment, from the first to the last GPS fix within $\pm15$~m of a cruise altitude set per flight, because the IMU offset of the ground truth can be unreliable during climb and descent.

\begin{table}
    \centering
    \caption{\textbf{Test sequences.} Condition: overlap with the training data. Stitched rows: the in-region flight against the stitched basemap. $^{\ast}$: frames stitched into the Boson+ training orthomosaic of Region A. Frames: recorded thermal frames (evaluated: one per new GPS fix).}\label{offline_seq}
    \resizebox{\linewidth}{!}{
    \begin{tabular}{lllccr}
        \toprule
        \textbf{Sensor} & \textbf{Flight} & \textbf{Condition} & \textbf{Basemap} & \textbf{Thermal} & \textbf{Frames (eval.)}\\
        \midrule
        Boson+ & A1$^{\ast}$ & In-region & 2025-02 & 2024-12 & 29\,330 (4\,658)\\
        Boson+ & A2$^{\ast}$ & In-region & 2025-02 & 2024-12 & 28\,200 (4\,471)\\
        Boson+ & C1 & Held-out area & 2023-05 & 2024-08 & 20\,460 (1\,687)\\
        Boson+ & B1 & Held-out area & 2023 summer & 2024-08 & 26\,395 (2\,020)\\
        Boson+ & A1 (stitched) & Stitched map & 2025-09 & 2024-12 & 29\,330 (4\,658)\\
        Boson+ & B2 (night) & Night & 2023 summer & 2024-11 & 3\,025 (2\,377)\\
        Boson+ & B3 (night) & Night & 2023 summer & 2024-11 & 27\,833 (4\,141)\\
        \midrule
        Coin612 & A3 & In-region & 2025-02 & 2025-06 & 2\,359 (1\,873)\\
        Coin612 & A4 & Held-out area & 2025-02 & 2025-08 & 2\,145 (1\,659)\\
        Coin612 & B4 & Held-out area & 2023 summer & 2025-08 & 567 (398)\\
        Coin612 & A3 (stitched) & Stitched map & 2025-09 & 2025-06 & 2\,359 (1\,873)\\
        \bottomrule
    \end{tabular}}
    \vspace{-5pt}
\end{table}

In Table~\ref{offline_seq}, we group the test sequences by their overlap with the training data. \emph{In-region} replays a flight over a sub-area that the training split covers (the frames of A1 and A2, marked $^{\ast}$, were themselves stitched into the training orthomosaic). \emph{Held-out area} replays flights over sub-areas of the same regions that lie mostly outside the training sub-area of the same camera, although the synthetic training maps cover $49.2$--$83.4\%$ of them. \emph{Stitched map} replays the in-region flight against a basemap stitched from frames that a UAV with a grayscale camera captured over the area. \emph{Night} replays two flights over Region B flown after dark, whereas all training data were collected in daytime. Since the training split samples from all three regions, the held-out areas measure generalization to unseen sub-areas rather than to unseen regions.

\begin{table*}[t]
    \centering
    \caption{\textbf{Evaluation settings.} What centers the satellite crop and which steps of the method run in each setting. $K = 1$: no heading search. $R_{\mathrm{gate}}$: steady-state radius of the innovation gate.}
    \label{tab:settings}%
    \footnotesize\setlength{\tabcolsep}{4pt}
    \begin{tabular}{@{}>{\raggedright\arraybackslash}p{2.6cm} *{3}{>{\raggedright\arraybackslash}p{4.8cm}}@{}}
        \toprule
        & Open loop, real trajectory & Closed loop, real trajectory & Closed loop, flight simulation \\
        \midrule
        Crop centered at & ground truth of the previous frame $p^{t-1}_\mathrm{img}$ & filter prediction $\hat{p}^{t}$ & filter prediction $\hat{p}^{t}$ \\ \arrayrulecolor{black!35}\midrule[0.3pt]\arrayrulecolor{black}
        Navigation filter & none & 2-D Kalman filter & 2-D Kalman filter, closely following the simulated onboard estimate \\ \arrayrulecolor{black!35}\midrule[0.3pt]\arrayrulecolor{black}
        Odometry & ground-truth displacement & ground-truth displacement rotated by a constant heading bias ($0$, $1$ or $3\%$ drift) & simulated onboard estimate \\ \arrayrulecolor{black!35}\midrule[0.3pt]\arrayrulecolor{black}
        Heading for pre-alignment & recorded heading plus injected error & recorded heading plus injected error & heading from simulated onboard attitude estimate (replays: recorded heading plus injected error) \\ \arrayrulecolor{black!35}\midrule[0.3pt]\arrayrulecolor{black}
        Heading error injection & rotated satellite crop & rotated satellite crop & re-rendered thermal image (in the replays) \\ \arrayrulecolor{black!35}\midrule[0.3pt]\arrayrulecolor{black}
        Matching models & all (RotSTHN with $K = 1$, and $K = 1, 2, 4$ in the ablation) & IHN, STHN, UASTHN, RotSTHN with $K = 1, 4$ trained at $\pm45^\circ$ & RotSTHN trained at $\pm45^\circ$ with $K = 1$ ($K = 4$ in the replays) \\ \arrayrulecolor{black!35}\midrule[0.3pt]\arrayrulecolor{black}
        Uncertainty gate & $U^{\mathrm{TTA}} < \sigma_t$ of each model and $K$ (none for IHN and STHN) & $U^{\mathrm{TTA}} < \sigma_t$ of each model and $K$ (none for IHN and STHN) & $U^{\mathrm{TTA}} \leq 4$~px ($< 3$~px in the replays) \\ \arrayrulecolor{black!35}\midrule[0.3pt]\arrayrulecolor{black}
        Innovation gate & no & yes, $R_{\mathrm{gate}} \approx 47$~m & yes, $R_{\mathrm{gate}} \approx 75$~m \\ \arrayrulecolor{black!35}\midrule[0.3pt]\arrayrulecolor{black}
        Re-acquisition & no & yes, for UASTHN and RotSTHN & yes \\ \arrayrulecolor{black!35}\midrule[0.3pt]\arrayrulecolor{black}
        Offset correction & $\mathbf{b}_{\mathrm{corr}}$ fitted on the first $20\%$ of the cruise segment (not evaluated) & $\mathbf{b}_{\mathrm{corr}}$ fitted in the open loop & no \\ \arrayrulecolor{black!35}\midrule[0.3pt]\arrayrulecolor{black}
        Rejection reported & capture radius and uncertainty gate & capture radius, uncertainty gate and innovation gate & capture radius, uncertainty gate and innovation gate \\ \arrayrulecolor{black!35}\midrule[0.3pt]\arrayrulecolor{black}
        Matches fed back & no & yes & yes \\
    \arrayrulecolor{black!35}\midrule[0.3pt]\arrayrulecolor{black}
        Error reported & match error (image center) & state error (image center) & match error (UAV position) \\
        \bottomrule
    \end{tabular}
    \vspace{-15pt}
\end{table*}

\subsection{Implementation Details}\label{sec:impl}
Both stages of the coarse-to-fine pipeline are trained for 500k steps with AdamW ($\mathrm{lr} = 10^{-4}$, weight decay $10^{-5}$), gradient clipping at an L2 norm of $1.0$ per network, and batch size 16. The fine stage is trained from scratch on top of the final coarse checkpoint, and every model (seed $0$) is evaluated at its final checkpoint. UASTHN is trained as in~\cite{xiao2025uasthn}, with the full rotation range from the first step instead of the rotation curriculum. The rotation curriculum reaches $\theta^{\max}_{\mathrm{train}}$ after $T_\mathrm{c} = 100$k steps, and both stages use $n = 2$ iterations and $\gamma = 0.85$.

The encoders of RotSTHN have three residual stages (widths 64/128/128, depths 2/4/4) and project to $d = 256$ channels at $1/8$ of the input resolution, against one shared encoder at $1/4$ and six iterations per stage in STHN and UASTHN. The update block is widened from 128 to 512 channels with a $9\times9$ lookup window, and the coarse and fine stages have four and two pyramid levels.
 
All models except IHN are trained on the same data. IHN uses only the real data, as in~\cite{STHN}, since training with synthetic data is one of the additions of STHN to IHN. Each epoch samples the $13$ training maps, $7$ real and $6$ synthetic, equally. Each model takes either RGB satellite images or their luminance (grayscale input) and is tested with the same input, so only grayscale-input models can use the single-band stitched basemaps.
 
Satellite crops are $W_{\mathrm{S}} = \SI{1536}{px}$ and queries $W_{\mathrm{T}} = \SI{512}{px}$, so $R_{\mathrm{cap}} = \SI{512}{m}$. Both are resized to $W_\mathrm{R} = \SI{256}{px}$, so one input pixel is \SI{6}{m} on the satellite crop and \SI{2}{m} on the query, the scale gap that the fine stage removes. Augmentation applies perspective jitter, rescaling by up to $5\%$ and rotation up to $\theta^{\max}_{\mathrm{train}}$. In training, the fine-stage crop is also enlarged by up to $64$~px and shifted by up to $\pm64$~px. Training uses random sampling, with the crop offsets sampled once per step, and RotTTA uses grid sampling at test time, with $N = 5$ crops (the uncropped image and its four corner crops). In both, $o_c = \SI{32}{px}$ on the query, i.e., $16$~px of the network input. $U^{\mathrm{TTA}}$ and $\sigma_t$ are in pixels of this input. For numerical stability, a crop with a predicted corner out of bounds is replaced by the mean of the other crops.
 
In the closed-loop replays, the filter uses $\sigma_q = \SI{1}{m}$ and $\sigma_\mathrm{m} = \SI{15}{m}$, and the innovation gate uses $\epsilon = 0.01$ ($\chi^{2}_{2,\,0.99} = 9.21$), a disc of radius about $47$~m while matches are fused. Re-acquisition uses $T_\mathrm{r} = 30$ frames, $N_\mathrm{r} = 5$ and $d_\mathrm{r} = \SI{20}{m}$. The direction of travel $\psi^{t}$ is taken from the smoothed odometry.

Training and evaluation ran on NVIDIA A100, H100, H200 and B200 GPUs. Run alone on the Jetson AGX Orin, our framework takes $0.26$~s per frame ($0.22$~s with TensorRT optimization) for $K=1$ and $0.43$~s for $K=4$.
 
\subsection{Evaluation Protocol and Metrics}\label{sec:eval}
Besides the single-frame protocol that calibrates the uncertainty threshold, the experiments use three settings, summarized in Table~\ref{tab:settings}: open loop and closed loop on real trajectories, and closed loop in a flight simulator. They differ in what centers the satellite crop and which steps of the method run. Of the test sequences, we use A1 (stitched) both to calibrate the uncertainty threshold of the grayscale-input models and to make the design choices, and C1 only to calibrate the threshold of the RGB-input models.

\subsubsection{Uncertainty Threshold Calibration}\label{sec:calib_protocol}
The threshold on $U^{\mathrm{TTA}}$ is calibrated on a single-frame protocol, without the navigation filter. Each frame of a calibration flight is matched twice against the same satellite crop: once with its own thermal image ($D_\mathrm{c}$) and once with one of $351$ foggy thermal images ($D_\mathrm{f}$). The foggy images were recorded with a DJI Zenmuse H20T in Region B and are resized as a whole to the network input, without the center crop applied to the clear frames. The same set serves every calibration and every daytime sequence. As in training, the crop is centered at the ground truth plus a random offset of up to $512$~px. A foggy image practically never matches its crop, so every accepted foggy frame counts as a false acceptance. With $\beta = 0.4$, $\sigma_t$ is the $40$th percentile of the uncertainty of the foggy frames.
 
The threshold $\sigma_t$ is calibrated without rotation, for every checkpoint and every $K$, on the full flight of A1 (stitched) for grayscale-input models and of C1 for RGB-input models (Appendix~\ref{sec:appendix_thresholds}). Both are also test flights, and $\beta$ is set below $0.5$ because the bound holds only approximately on the other flights. The rejection rates and AUCs of this protocol are computed on the cruise segment, including its first $20\%$.
 
\subsubsection{Rotation Injection}\label{sec:eval_rot}
To evaluate robustness to heading errors, we rotate the north-up satellite crop $I_{\mathrm{S}}$ by $\theta_{\mathrm{sim}}$ when replaying the recorded real flights and leave their thermal data untouched. Since the query is pre-aligned with the recorded heading, this is equivalent to a heading error of $\theta_{\mathrm{sim}}$, while the ground truth and the offset correction are unchanged. The replays in the flight simulator rotate the thermal image instead. As a stress test for a drifting heading estimate, $\theta_{\mathrm{sim}}$ follows a random walk with Gaussian increments ($\sigma_{\mathrm{sim}} = 5^\circ$ per evaluated frame), clipped to $\pm\theta^{\max}_{\mathrm{sim}}$. The random seed is fixed, so in the open loop every model sees the same angles. At $\pm180^\circ$, the walk, clipped rather than wrapped, reaches every heading-error magnitude. A range of $\pm45^\circ$ covers normal flight, and $\pm180^\circ$ stands for a lost or wrongly initialized heading. Before the rotation, the basemap crop is enlarged by a factor of $|\cos\theta_{\mathrm{sim}}| + |\sin\theta_{\mathrm{sim}}|$, and afterwards it is center-cropped back, so that its corners contain map content.
 
\subsubsection{Open-Loop Replay and Metrics}\label{sec:metrics}
All experiments on the test sequences except the single-frame protocol replay the recorded flights through the full system. A frame is evaluated at every new GPS fix of the cruise segment, after the frames that calibrate the offset correction. In the open-loop replay, each satellite crop is centered at the ground truth of the previous GPS fix, so no match is fed back.

A frame is rejected if its prediction falls outside the capture radius $R_{\mathrm{cap}}$ or its uncertainty $U^{\mathrm{TTA}}$ reaches the threshold $\sigma_t$ of the model. Frames whose ground truth lies outside the capture radius (at most seven per sequence in the open loop) count as evaluated but are neither matched nor rejected. The rejection rate is the share of evaluated frames that are rejected, and matched frames that are not rejected are accepted.

Localization accuracy is the mean distance (m) between the predicted image center $p^{t}_{\mathrm{pred}}$ and the ground-truth image center $p^{t}_{\mathrm{img}}$ over accepted frames, after the offset correction in the open-loop experiments and the closed-loop replays, and before it in the ablation study. The translation $\mathbf{b}_{\mathrm{corr}}$ is fitted on the matches of RotSTHN ($\pm45^\circ$, $K=1$, same input) that pass the uncertainty gate in the first $20\%$ of the cruise segment. On the Boson+ flights, its component along the direction of travel ranges from $-2.2$ to $26.3$~m.

Besides the error over the accepted frames (w/ UG), we report the error over all matched frames (w/o UG), which covers the same frames for every method. The heading estimation error is the absolute difference, wrapped to $[0^\circ, 180^\circ]$, between the injected rotation and the predicted one: the selected candidate heading plus the rotation of a least-squares rigid fit (Kabsch algorithm~\cite{kabsch1976solution}) that maps the four corners of the query to its four predicted corners. An error above $90^\circ$ counts as a flip. Since a model can lower its error by rejecting more frames, error and rejection rate must be read together.
 
\begin{figure}[t]
    \centering
    \includegraphics[width=\linewidth]{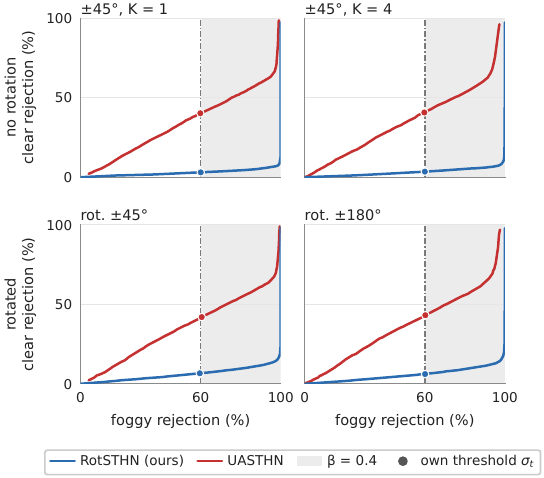}\vspace{-15pt}
    \caption{\textbf{Uncertainty of RotSTHN and UASTHN.} Both trained at $\pm45^\circ$, without ($K=1$) and with ($K=4$) heading search. A1 (stitched), single-frame protocol, without rotation (top) and with rotation (bottom: $\pm45^\circ$ for $K=1$, $\pm180^\circ$ for $K=4$). Each curve traces the rejection rate of clear frames ($D_\mathrm{c}$) against that of foggy frames ($D_\mathrm{f}$) as the threshold on $U^\mathrm{TTA}$ decreases. Shaded: foggy rejection of at least $60\%$ ($\beta = 0.4$). Markers: the threshold $\sigma_t$ of each model, calibrated without rotation.}
    \label{fig:ue_study}
\end{figure}

\begin{table}[t]
    \centering
    \caption{\textbf{Foggy rejection and separation across sequences.} Daytime sequences, single-frame protocol, grayscale input, without rotation. Left: share of the foggy frames (\%) rejected by the RotSTHN thresholds calibrated on A1 (stitched). Right: AUC of RotSTHN (Ours) and UASTHN (UAS.), both trained at $\pm45^\circ$, with $K=1$ and $K=4$, and of the one-stage RotSTHN trained without the RotTTA loss (w/o $\mathcal{L}_\mathrm{RotTTA}$, $K=1$). Bold: highest AUC per row and $K$.}
    \label{tab:fog_transfer}%
    \scriptsize\setlength{\tabcolsep}{1.6pt}%
    \begin{tabular}{@{}l ccccc ccccc@{}}
        \toprule
         & \multicolumn{5}{c}{Foggy rejection (\%)} & \multicolumn{5}{c}{AUC} \\
        \cmidrule(lr){2-6} \cmidrule(l){7-11}
        $\theta^{\max}_{\mathrm{train}}$ & \multicolumn{2}{c}{$\pm45^\circ$} & \multicolumn{2}{c}{$\pm90^\circ$} & $\pm180^\circ$ & \multicolumn{5}{c}{$\pm45^\circ$} \\
        $K$ & 1 & 4 & 1 & 2 & 1 & \multicolumn{3}{c}{1} & \multicolumn{2}{c}{4} \\
        \cmidrule(lr){7-9} \cmidrule(l){10-11}
         & & & & & & Ours & \shortstack{w/o\\$\mathcal{L}_\mathrm{RotTTA}$} & UAS. & Ours & UAS. \\
        \midrule
        \multicolumn{11}{@{}l}{\textit{Boson+}} \\
        A1 & 59.5 & 59.0 & 58.4 & 59.1 & 56.5 & \textbf{1.00} & \textbf{1.00} & 0.99 & \textbf{1.00} & 0.99 \\
        A2 & 59.8 & 58.5 & 59.0 & 60.2 & 52.7 & \textbf{1.00} & 0.99 & \textbf{1.00} & \textbf{1.00} & 0.99 \\
        C1 & 55.5 & 56.9 & 42.9 & 45.1 & 49.2 & \textbf{0.99} & 0.93 & \textbf{0.99} & \textbf{0.99} & 0.98 \\
        B1 & 58.0 & 57.7 & 39.6 & 44.0 & 52.6 & 0.99 & 0.78 & \textbf{1.00} & \textbf{0.99} & \textbf{0.99} \\
        A1 (stitched) & 60.0 & 60.0 & 59.9 & 59.9 & 60.0 & \textbf{0.97} & 0.95 & 0.66 & \textbf{0.97} & 0.65 \\
        \midrule
        \multicolumn{11}{@{}l}{\textit{Coin612}} \\
        A3 & 61.4 & 59.2 & 61.2 & 62.2 & 56.4 & \textbf{0.98} & 0.86 & 0.93 & \textbf{0.98} & 0.93 \\
        A4 & 59.4 & 58.1 & 59.8 & 62.2 & 57.6 & \textbf{0.87} & 0.82 & 0.83 & \textbf{0.86} & 0.83 \\
        B4 & 54.6 & 55.0 & 38.6 & 43.8 & 54.6 & \textbf{1.00} & 0.99 & \textbf{1.00} & \textbf{1.00} & 0.99 \\
        A3 (stitched) & 58.4 & 58.2 & 56.9 & 58.6 & 53.6 & \textbf{0.82} & 0.64 & 0.48 & \textbf{0.84} & 0.41 \\
        \bottomrule
    \end{tabular}
    \vspace{-15pt}
\end{table}

\begin{figure*}[t]
    \centering
    \includegraphics[width=0.9\linewidth]{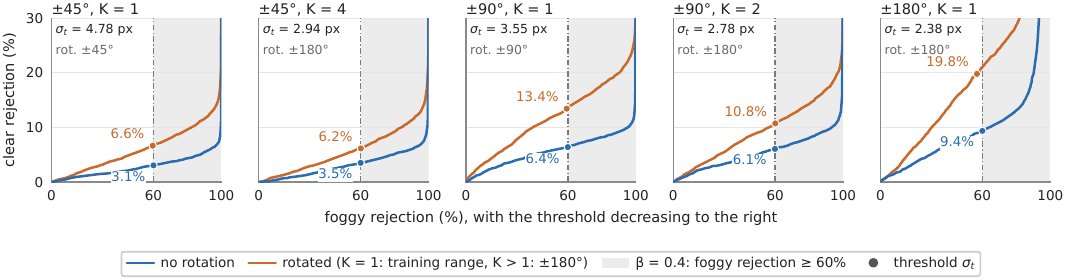}\vspace{-8pt}
    \caption{\textbf{Rejection across training ranges, heading search and rotation.} RotSTHN on A1 (stitched), protocol, axes and shading as in Fig.~\ref{fig:ue_study}, without rotation (blue) and with rotation (orange: $K=1$ at its training range, $K>1$ at $\pm180^\circ$). Markers: the threshold $\sigma_t$ of each configuration, calibrated without rotation, with the share of the clear frames it rejects.}
    \label{fig:abl_threshold}
    \vspace{-10pt}
\end{figure*}

\begin{table*}[t]
\centering
\setlength{\tabcolsep}{4pt}%
\setlength{\aboverulesep}{0pt}\setlength{\belowrulesep}{0pt}\setlength{\extrarowheight}{2pt}%
\caption{\textbf{Open-loop generalization experiments, Boson+ sensor.} Err: mean localization error over accepted frames after the offset correction (m). Results before the correction: Appendix~\ref{sec:appendix_offset}. Rej: rejected frames (\%), with the threshold $\sigma_t$ of each model. IHN and STHN have no uncertainty gate, so their Rej counts only predictions outside the capture radius. $^{\ast}$: frames stitched into the Boson+ training orthomosaic of Region A. Bold: lowest Err per column within each block of rows. Rej is not ranked.}
\label{tab:deploy_bosonplus}%
\scriptsize
\begin{tabular}{lll|cc|cc|cc|cc|cc|cc|cc}
\toprule
& & & \multicolumn{4}{c|}{\textbf{In-region}} & \multicolumn{4}{c|}{\textbf{Held-out area}} & \multicolumn{2}{c|}{\textbf{Stitched map}} & \multicolumn{4}{c}{\textbf{Night}} \\
\cmidrule(lr){4-7}\cmidrule(lr){8-11}\cmidrule(lr){12-13}\cmidrule(lr){14-17}
& & & \multicolumn{2}{c|}{A1$^{\ast}$} & \multicolumn{2}{c|}{A2$^{\ast}$} & \multicolumn{2}{c|}{C1} & \multicolumn{2}{c|}{B1} & \multicolumn{2}{c|}{A1 (stitched)} & \multicolumn{2}{c|}{B2} & \multicolumn{2}{c}{B3} \\
\cmidrule(lr){4-5}\cmidrule(lr){6-7}\cmidrule(lr){8-9}\cmidrule(lr){10-11}\cmidrule(lr){12-13}\cmidrule(lr){14-15}\cmidrule(lr){16-17}
Method & Basemap input & $\theta^{\max}_{\mathrm{train}}$ & Err & Rej & Err & Rej & Err & Rej & Err & Rej & Err & Rej & Err & Rej & Err & Rej \\[2pt]
\midrule
    IHN~\cite{cao2022iterative}    & RGB  & $\pm45^\circ$ & 10.3 & 0.0 & 10.0 & 0.0 & 62.9 & 0.1 & 30.1 & 0.0 & \multicolumn{2}{c|}{n/a (grayscale)} & 14.3 & 0.0 & 26.7 & 0.0 \\
    STHN (one-stage)~\cite{STHN}   & RGB  & $\pm45^\circ$ & 9.2 & 0.0 & 10.0 & 0.0 & 23.8 & 0.0 & 14.4 & 0.0 & \multicolumn{2}{c|}{n/a (grayscale)} & 6.6 & 0.0 & 16.2 & 0.0 \\
    STHN (two-stage)~\cite{STHN}   & RGB  & $\pm45^\circ$ & \textbf{5.5} & 0.0 & 7.9 & 0.0 & 18.7 & 0.0 & \textbf{12.8} & 0.0 & \multicolumn{2}{c|}{n/a (grayscale)} & 6.3 & 0.0 & \textbf{15.6} & 0.0 \\
    UASTHN~\cite{xiao2025uasthn}   & RGB  & $\pm45^\circ$ & 5.6 & 0.0 & 7.8 & 0.0 & 16.7 & 1.5 & 12.9 & 0.0 & \multicolumn{2}{c|}{n/a (grayscale)} & 6.3 & 0.0 & 15.8 & 0.0 \\
    RotSTHN (ours)                 & RGB  & $\pm45^\circ$ & 5.7 & 0.0 & \textbf{7.6} & 0.0 & \textbf{15.9} & 1.6 & 13.2 & 0.5 & \multicolumn{2}{c|}{n/a (grayscale)} & \textbf{6.0} & 0.0 & 16.0 & 0.0 \\
    \cmidrule(lr){1-17}
    UASTHN~\cite{xiao2025uasthn}   & RGB  & $\pm90^\circ$ & 9.0 & 2.9 & 10.6 & 1.1 & 40.1 & 25.8 & 14.4 & 2.0 & \multicolumn{2}{c|}{n/a (grayscale)} & 9.0 & 1.3 & \textbf{15.8} & 0.6 \\
    RotSTHN (ours)                 & RGB  & $\pm90^\circ$ & \textbf{5.8} & 0.0 & \textbf{7.6} & 0.0 & \textbf{16.1} & 7.8 & \textbf{13.2} & 0.7 & \multicolumn{2}{c|}{n/a (grayscale)} & \textbf{6.0} & 0.0 & 16.0 & 0.0 \\
    \cmidrule(lr){1-17}
    UASTHN~\cite{xiao2025uasthn}   & RGB  & $\pm180^\circ$ & 26.9 & 13.0 & 25.5 & 8.1 & 128.1 & 57.8 & 40.1 & 39.0 & \multicolumn{2}{c|}{n/a (grayscale)} & 20.7 & 13.2 & 53.1 & 41.4 \\
    RotSTHN (ours)                 & RGB  & $\pm180^\circ$ & \textbf{6.2} & 0.3 & \textbf{8.1} & 1.2 & \textbf{17.0} & 16.4 & \textbf{13.1} & 5.2 & \multicolumn{2}{c|}{n/a (grayscale)} & \textbf{6.8} & 0.1 & \textbf{15.0} & 0.1 \\
    \midrule
    IHN~\cite{cao2022iterative}    & Gray & $\pm45^\circ$ & 11.8 & 0.0 & 12.1 & 0.0 & 119.8 & 0.9 & 53.2 & 0.0 & 154.2 & 1.7 & 21.8 & 0.0 & 32.7 & 0.0 \\
    STHN (one-stage)~\cite{STHN}   & Gray & $\pm45^\circ$ & 8.1 & 0.0 & 9.7 & 0.0 & 19.5 & 0.0 & 16.3 & 0.0 & 122.7 & 1.4 & 7.8 & 0.0 & 16.0 & 0.0 \\
    STHN (two-stage)~\cite{STHN}   & Gray & $\pm45^\circ$ & 6.5 & 0.0 & 8.8 & 0.0 & 17.0 & 0.0 & \textbf{11.7} & 0.0 & 115.8 & 1.2 & 6.5 & 0.0 & \textbf{15.8} & 0.0 \\
    UASTHN~\cite{xiao2025uasthn}   & Gray & $\pm45^\circ$ & 6.5 & 0.1 & 8.8 & 0.0 & 16.5 & 0.9 & 12.5 & 0.0 & 61.0 & 35.8 & 6.3 & 0.0 & 16.3 & 0.0 \\
    RotSTHN (ours)                 & Gray & $\pm45^\circ$ & \textbf{5.9} & 0.0 & \textbf{7.6} & 0.0 & \textbf{16.2} & 0.4 & 13.2 & 0.0 & \textbf{9.0} & 2.5 & \textbf{6.2} & 0.0 & 16.7 & 0.0 \\
    \cmidrule(lr){1-17}
    UASTHN~\cite{xiao2025uasthn}   & Gray & $\pm90^\circ$ & 10.1 & 1.1 & 11.9 & 0.7 & 35.5 & 10.6 & 13.8 & 0.3 & 100.6 & 31.3 & 7.3 & 0.1 & \textbf{15.3} & 0.1 \\
    RotSTHN (ours)                 & Gray & $\pm90^\circ$ & \textbf{5.2} & 0.0 & \textbf{7.4} & 0.2 & \textbf{16.8} & 7.4 & \textbf{13.0} & 1.6 & \textbf{9.7} & 7.0 & \textbf{6.6} & 0.0 & 15.5 & 0.0 \\
    \cmidrule(lr){1-17}
    UASTHN~\cite{xiao2025uasthn}   & Gray & $\pm180^\circ$ & 30.8 & 8.7 & 28.3 & 5.4 & 151.1 & 47.3 & 39.4 & 24.4 & 222.0 & 50.4 & 16.0 & 8.0 & 35.3 & 14.1 \\
    RotSTHN (ours)                 & Gray & $\pm180^\circ$ & \textbf{5.8} & 0.1 & \textbf{7.7} & 0.3 & \textbf{16.9} & 14.1 & \textbf{12.8} & 4.2 & \textbf{9.4} & 10.8 & \textbf{7.3} & 0.1 & \textbf{15.4} & 0.1 \\
\bottomrule
\end{tabular}
\vspace{-10pt}
\end{table*}

\subsubsection{Closed-Loop Replay}\label{sec:eval_replay}
To test whether the matching keeps track when its own output is fed back, we replay four sequences in closed loop: A1 (stitched) and A3 (stitched), one per camera, against a grayscale stitched basemap, and C1 and the night flight B3 against the RGB basemap. Each crop is centered at the prediction $\hat{p}^{t}$ of the filter, started at the last GPS fix of the calibration frames, so the replay evaluates the same frames as the open loop. The offset correction uses the $\mathbf{b}_{\mathrm{corr}}$ of the open-loop replay, and a match that fails the innovation gate counts as rejected unless it triggers re-acquisition.
 
The odometry is either ideal (the ground-truth displacement) or drifting: every step is rotated by a constant heading bias $\delta\psi = \arcsin(d/100)$, always in the same direction, with $d = 1$ or $3$. Dead reckoning is then off by $d\%$ of the net displacement, an error that grows by $d\%$ of the distance flown on a straight leg and shrinks again on the way back. Across the four sequences, the odometry alone has a mean error of $22.8$--$92.8$~m at $1\%$ and $68.4$--$278.5$~m at $3\%$ drift.
 
We compare the $\pm45^\circ$ RotSTHN with $K=1$ and $K=4$ against the $\pm45^\circ$ IHN, STHN (two-stage) and UASTHN. UASTHN and RotSTHN use their calibrated thresholds. IHN and STHN rely on the capture radius and the innovation gate alone and do not re-acquire: without an uncertainty gate, every match that fails the innovation gate would vote for re-acquisition, and mutually consistent wrong matches could move the estimate to a wrong place. As an ablation, UASTHN and RotSTHN are also replayed on A1 (stitched) and C1 without the innovation gate, fusing every match that passes the uncertainty gate.
 
We report the rejection rate and the state error, i.e., the distance of the filter estimate from the ground truth on every frame. The track is lost when the ground truth leaves the capture radius of the crop. While it is lost, the injected heading walk pauses, and the lost frames count in the state error but not as rejected. Each configuration is replayed once, and a run can change with small numerical differences, e.g., between GPU types. The replay shows whether the matching keeps the crop on the true position, not the navigation accuracy in flight.
 
\subsubsection{Closed-Loop Simulator Evaluation}\label{sec:eval_closed}
The replays of real trajectories emulate a heading error by rotating the satellite crop, since rotating a recorded thermal image leaves black borders. To rotate the thermal image itself, as an incorrect heading does on board, we run RotSTHN in a flight simulator, which renders complete thermal images for any heading. The simulator models a fixed-wing aircraft cruising at about $540$~m above ground and $23$~m/s, whose nadir thermal camera ($640\times512$~px, $10$~Hz) renders terrain textured with thermal orthomosaics of Region A. After GNSS is cut, the route continues for $52.8$~km ($38.7$~min). Once per second, RotSTHN ($\pm45^\circ$, $K=1$) matches a query against the stitched basemap, and the matches that pass its gates are accepted. The simulation also runs the other onboard components, i.e., odometry, the onboard estimator, and the autopilot, which flies on the estimate. These components are beyond the scope of this paper, so we only report the matches of RotSTHN: their error with respect to the true position of the aircraft from the physics engine, and how many of them are accepted. Without matches, the onboard estimate drifts more than $100$~m from the true position within $9.2$~km.

We also replay this run five times with $K=4$, each under one seed of the heading-error walk (up to $\pm180^\circ$), re-rendering every query with the erroneous heading. The replays keep the recorded odometry and path, and accept the matches with $U^\mathrm{TTA} < 3$~px that pass the innovation gate.

\section{Results}\label{sec:results}
\subsection{Uncertainty and Threshold Calibration}\label{sec:calib}
Figure~\ref{fig:ue_study} compares the uncertainty of RotSTHN and UASTHN on A1 (stitched) as a detector of foggy frames. RotSTHN separates foggy from clear frames (area under the ROC curve, AUC, $0.97$): its threshold, set to reject $60\%$ of the foggy frames, rejects only $3.1\%$ of the clear ones. The uncertainty of UASTHN is high on both, with an AUC of $0.66$, and its threshold rejects $40.2\%$ of the clear frames. This makes UASTHN create large rejection gaps during flights.

Figure~\ref{fig:abl_threshold} repeats this for the RotSTHN models of all training ranges. The share of clear frames rejected grows with the range (from $3.1\%$ at $\pm45^\circ$ to $9.4\%$ at $\pm180^\circ$, $K=1$) and roughly doubles under rotation, and rises least for $\pm45^\circ$ with $K=4$ (by $2.7$ points, from $3.5\%$ to $6.2\%$). 

Table~\ref{tab:fog_transfer} shows how the uncertainty and the thresholds transfer across the nine daytime sequences. On four of them, A3, A4 and the two stitched maps, UASTHN matches the clear frames worse (by $4.3$--$177.4$~m in Tables~\ref{tab:deploy_bosonplus} and~\ref{tab:deploy_coin612}), so its uncertainty rises on them as well, and RotSTHN separates better, most clearly on the two stitched maps ($0.97$ vs.\ $0.66$ and $0.82$ vs.\ $0.48$).

Calibrated on A1 (stitched), the threshold of the $\pm45^\circ$ model rejects $54.6$--$61.4\%$ of the foggy frames on the other eight sequences and at most $1.7\%$ of the clear frames on six of them (up to $20.2\%$ on A3 (stitched)), whereas that of the $\pm90^\circ$ model rejects as few as $38.6\%$ of the foggy frames. The RGB-input thresholds, calibrated on C1, reject $53.0$--$74.7\%$ of the foggy frames on the other RGB sequences, and in most cases at most $6.2\%$ of the clear ones (up to $39.2\%$ on A4). How well a threshold transfers therefore depends on the model and the sequence, a limitation of calibrating on a single flight.

Training with $\mathcal{L}_\mathrm{RotTTA}$ improves this separation: a one-stage RotSTHN trained at $\pm45^\circ$ without it has a lower AUC on every sequence but A1, where both reach $1.00$.

\begin{table*}[t]
\centering
\setlength{\tabcolsep}{5pt}%
\setlength{\aboverulesep}{0pt}\setlength{\belowrulesep}{0pt}\setlength{\extrarowheight}{2pt}%
\caption{\textbf{Open-loop generalization experiments, Coin612 sensor.} Same protocol, metrics and bold as Table~\ref{tab:deploy_bosonplus}.}
\label{tab:deploy_coin612}%
\begin{tabular}{lll|cc|cc|cc|cc}
\toprule
& & & \multicolumn{2}{c|}{\textbf{In-region}} & \multicolumn{4}{c|}{\textbf{Held-out area}} & \multicolumn{2}{c}{\textbf{Stitched map}} \\
\cmidrule(lr){4-5}\cmidrule(lr){6-9}\cmidrule(lr){10-11}
& & & \multicolumn{2}{c|}{A3} & \multicolumn{2}{c|}{A4} & \multicolumn{2}{c|}{B4} & \multicolumn{2}{c}{A3 (stitched)} \\
\cmidrule(lr){4-5}\cmidrule(lr){6-7}\cmidrule(lr){8-9}\cmidrule(lr){10-11}
Method & Basemap input & $\theta^{\max}_{\mathrm{train}}$ & Err & Rej & Err & Rej & Err & Rej & Err & Rej \\[2pt]
\midrule
    IHN~\cite{cao2022iterative}    & RGB  & $\pm45^\circ$ & 27.1 & 0.0 & 69.7 & 0.1 & 21.1 & 0.0 & \multicolumn{2}{c}{n/a (grayscale)} \\
    STHN (one-stage)~\cite{STHN}   & RGB  & $\pm45^\circ$ & 28.9 & 0.1 & 76.9 & 0.1 & 15.2 & 0.0 & \multicolumn{2}{c}{n/a (grayscale)} \\
    STHN (two-stage)~\cite{STHN}   & RGB  & $\pm45^\circ$ & 18.2 & 0.0 & 64.6 & 1.1 & 15.3 & 0.0 & \multicolumn{2}{c}{n/a (grayscale)} \\
    UASTHN~\cite{xiao2025uasthn}   & RGB  & $\pm45^\circ$ & 14.0 & 3.5 & 38.1 & 14.3 & 15.1 & 0.0 & \multicolumn{2}{c}{n/a (grayscale)} \\
    RotSTHN (ours)                 & RGB  & $\pm45^\circ$ & \textbf{8.7} & 1.1 & \textbf{24.1} & 17.8 & \textbf{14.9} & 0.0 & \multicolumn{2}{c}{n/a (grayscale)} \\
    \cmidrule(lr){1-11}
    UASTHN~\cite{xiao2025uasthn}   & RGB  & $\pm90^\circ$ & 18.3 & 16.9 & 50.4 & 44.0 & 16.0 & 0.5 & \multicolumn{2}{c}{n/a (grayscale)} \\
    RotSTHN (ours)                 & RGB  & $\pm90^\circ$ & \textbf{9.2} & 5.1 & \textbf{30.7} & 24.6 & \textbf{14.5} & 0.0 & \multicolumn{2}{c}{n/a (grayscale)} \\
    \cmidrule(lr){1-11}
    UASTHN~\cite{xiao2025uasthn}   & RGB  & $\pm180^\circ$ & 40.8 & 26.6 & 108.0 & 51.4 & 37.8 & 31.7 & \multicolumn{2}{c}{n/a (grayscale)} \\
    RotSTHN (ours)                 & RGB  & $\pm180^\circ$ & \textbf{9.4} & 16.4 & \textbf{29.4} & 35.8 & \textbf{14.9} & 0.0 & \multicolumn{2}{c}{n/a (grayscale)} \\
    \midrule
    IHN~\cite{cao2022iterative}    & Gray & $\pm45^\circ$ & 33.2 & 0.0 & 88.8 & 0.2 & 26.5 & 0.0 & 183.1 & 0.7 \\
    STHN (one-stage)~\cite{STHN}   & Gray & $\pm45^\circ$ & 32.2 & 0.1 & 79.0 & 0.4 & 16.5 & 0.0 & 213.5 & 1.1 \\
    STHN (two-stage)~\cite{STHN}   & Gray & $\pm45^\circ$ & 18.5 & 0.0 & 59.5 & 0.3 & \textbf{14.4} & 0.0 & 184.5 & 0.9 \\
    UASTHN~\cite{xiao2025uasthn}   & Gray & $\pm45^\circ$ & 13.0 & 3.3 & 39.3 & 16.1 & 14.5 & 0.0 & 199.6 & 61.6 \\
    RotSTHN (ours)                 & Gray & $\pm45^\circ$ & \textbf{8.7} & 0.6 & \textbf{27.4} & 10.4 & 15.0 & 0.0 & \textbf{22.2} & 14.4 \\
    \cmidrule(lr){1-11}
    UASTHN~\cite{xiao2025uasthn}   & Gray & $\pm90^\circ$ & 24.0 & 7.8 & 66.5 & 27.4 & 15.2 & 0.0 & 206.8 & 50.8 \\
    RotSTHN (ours)                 & Gray & $\pm90^\circ$ & \textbf{9.6} & 5.4 & \textbf{32.6} & 23.6 & \textbf{15.0} & 0.0 & \textbf{37.7} & 36.9 \\
    \cmidrule(lr){1-11}
    UASTHN~\cite{xiao2025uasthn}   & Gray & $\pm180^\circ$ & 42.5 & 20.8 & 127.1 & 44.2 & 38.8 & 15.3 & 330.0 & 62.5 \\
    RotSTHN (ours)                 & Gray & $\pm180^\circ$ & \textbf{9.7} & 12.2 & \textbf{33.0} & 33.0 & \textbf{15.1} & 0.0 & \textbf{34.0} & 47.1 \\
\bottomrule
\end{tabular}
\vspace{-10pt}
\end{table*}

\subsection{Open-Loop Localization Results}\label{sec:loc_results}
Tables~\ref{tab:deploy_bosonplus} and~\ref{tab:deploy_coin612} report the open-loop experiments per sensor, with columns for the conditions of Section~\ref{sec:eval_seq}. IHN and STHN are trained at $\theta^{\max}_{\mathrm{train}} = \pm45^\circ$, UASTHN and RotSTHN at $\pm45^\circ$, $\pm90^\circ$ and $\pm180^\circ$. The baselines keep their own training recipe, without the rotation curriculum, so the comparison measures the architecture and training of RotSTHN together. The heading is assumed known, as is conventional for local matching, and RotSTHN runs without the search ($K=1$). 

\begin{table}[t]
    \centering
    \caption{\textbf{Heading estimation error of UASTHN and RotSTHN} in degrees, in the open-loop replays at the training ranges of RotSTHN, both without heading search ($K=1$). Rotated: heading error injected within the training range. Mean error over all matched frames (w/o) and over accepted frames (w/). Bold: the lower of the two methods.}
    \label{tab:yaw_compare}
    \scriptsize\setlength{\tabcolsep}{2.6pt}
    \begin{tabular}{@{}ll *{8}{r}@{}}
        \toprule
         & & \multicolumn{4}{c}{C1 (RGB)} & \multicolumn{4}{c}{A1 (stitched)} \\
        \cmidrule(lr){3-6} \cmidrule(l){7-10}
         & & \multicolumn{2}{c}{Unrotated} & \multicolumn{2}{c}{Rotated} & \multicolumn{2}{c}{Unrotated} & \multicolumn{2}{c}{Rotated} \\
        \cmidrule(lr){3-4} \cmidrule(lr){5-6} \cmidrule(lr){7-8} \cmidrule(l){9-10}
        $\theta^{\max}_{\mathrm{train}}$ & Method & w/o & w/ & w/o & w/ & w/o & w/ & w/o & w/ \\
        \midrule
        \multirow{2}{*}{$\pm45^\circ$} & UASTHN~\cite{xiao2025uasthn} & \textbf{4.7} & \textbf{4.6} & 5.5 & 5.1 & 12.7 & 8.0 & 13.2 & 8.2 \\
         & RotSTHN (ours) & \textbf{4.7} & \textbf{4.6} & \textbf{4.7} & \textbf{4.5} & \textbf{2.0} & \textbf{1.9} & \textbf{3.1} & \textbf{2.5} \\
        \midrule
        \multirow{2}{*}{$\pm90^\circ$} & UASTHN~\cite{xiao2025uasthn} & 18.7 & 13.8 & 29.4 & 22.4 & 27.8 & 20.1 & 38.3 & 29.4 \\
         & RotSTHN (ours) & \textbf{6.2} & \textbf{5.2} & \textbf{6.2} & \textbf{5.0} & \textbf{4.7} & \textbf{3.0} & \textbf{9.7} & \textbf{5.5} \\
        \midrule
        \multirow{2}{*}{$\pm180^\circ$} & UASTHN~\cite{xiao2025uasthn} & 66.9 & 51.1 & 56.0 & 42.4 & 84.8 & 72.2 & 70.9 & 63.9 \\
         & RotSTHN (ours) & \textbf{17.8} & \textbf{8.4} & \textbf{17.1} & \textbf{8.4} & \textbf{18.4} & \textbf{8.1} & \textbf{19.1} & \textbf{10.0} \\
        \bottomrule
    \end{tabular}
    \vspace{-15pt}
\end{table}

\begin{figure}[t]
    \centering
    \includegraphics[width=\linewidth]{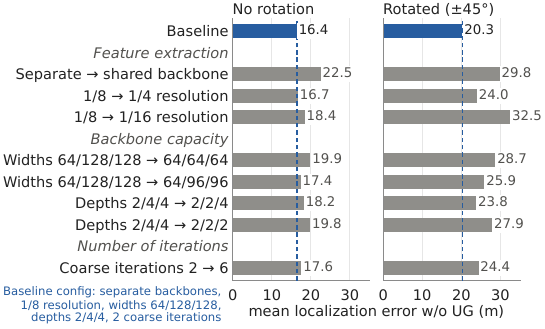}\vspace{-15pt}
    \caption{\textbf{One-stage ablation at $\pm45^\circ$ training rotation} on A1 (stitched): mean localization error before offset correction over all matched frames (w/o UG), without rotation (left) and with heading error injected within $\pm45^\circ$ (right). Baseline: the one-stage RotSTHN. Every other bar changes one of its components. Dashed lines: the baseline performance.}
    \label{fig:abl_45}
    \vspace{-15pt}
\end{figure}

The $\pm45^\circ$ methods other than IHN are within $7.9$~m of each other on the satellite basemaps, except on A3 and A4, where RotSTHN has the lowest error, and the stitched maps separate the methods. The wider training ranges show the cost of tolerating larger heading errors: at $\pm180^\circ$, the error of UASTHN is $1.7$--$9.2$ times that at $\pm45^\circ$, at up to $62.5\%$ rejection, whereas RotSTHN is at most $5.6$~m worse than at $\pm45^\circ$ in every column but A3 (stitched) ($+11.8$~m), at up to $47.1\%$ rejection. On the night flights, UASTHN rejects up to $41.4\%$ of the frames at $\pm180^\circ$, RotSTHN at most $0.1\%$. Table~\ref{tab:yaw_compare} adds the mean heading estimation error (Section~\ref{sec:metrics}). At $\pm180^\circ$, $20$--$46\%$ of the accepted frames of UASTHN are more than $90^\circ$ off, against at most $4.4\%$ for RotSTHN in every range.

\begin{table*}[!t]
    \centering
    \definecolor{unusable}{rgb}{0.80,0.10,0.10}%
    \newcommand{\nog}[1]{\textcolor{black!60}{#1}}%
    \caption{\textbf{Closed-loop replay}. Mean state error over all frames (m) and rejected frames in total (Rej, \%) at $0$, $1$ and $3\%$ odometry drift, without and with injected heading error (Test). All methods trained at $\pm45^\circ$. 
    Odometry alone: mean error of the filter without any match. 
    $^\dagger$: track lost at least once. \textcolor{unusable}{Red}: Rej above $50\%$, which we consider unusable. Bold: lowest state error per column and sequence, red and gray excluded. \nog{Gray}: without the innovation gate.}
    \label{tab:closed_replay}%
    \scriptsize\setlength{\tabcolsep}{3.5pt}
    \begin{tabular}{@{}l *{9}{r} @{\hspace{8pt}} *{9}{r}@{}}
        \toprule
         & \multicolumn{9}{c}{State error (m)} & \multicolumn{9}{c}{Rej (\%)} \\
        \cmidrule(lr){2-10} \cmidrule(l){11-19}
        Test & \multicolumn{3}{c}{None} & \multicolumn{3}{c}{$\pm45^\circ$} & \multicolumn{3}{c}{$\pm180^\circ$} & \multicolumn{3}{c}{None} & \multicolumn{3}{c}{$\pm45^\circ$} & \multicolumn{3}{c}{$\pm180^\circ$} \\
        \cmidrule(lr){2-4} \cmidrule(lr){5-7} \cmidrule(lr){8-10} \cmidrule(lr){11-13} \cmidrule(lr){14-16} \cmidrule(lr){17-19}
        Drift & $0\%$ & $1\%$ & $3\%$ & $0\%$ & $1\%$ & $3\%$ & $0\%$ & $1\%$ & $3\%$ & $0\%$ & $1\%$ & $3\%$ & $0\%$ & $1\%$ & $3\%$ & $0\%$ & $1\%$ & $3\%$ \\
        \midrule
        \multicolumn{19}{@{}l}{\textit{A1 (stitched): Boson+, grayscale stitched basemap, $4658$ frames, odometry alone $26.3$ / $78.9$~m at $1$ / $3\%$ drift}} \\
        IHN & \textcolor{unusable}{24.3} & \textcolor{unusable}{25.1} & \textcolor{unusable}{87.0} & \textcolor{unusable}{29.4} & \textcolor{unusable}{29.9} & \textcolor{unusable}{202.3} & \textcolor{unusable}{125.1} & \textcolor{unusable}{126.0} & \textcolor{unusable}{130.1} & \textcolor{unusable}{74.3} & \textcolor{unusable}{73.4} & \textcolor{unusable}{89.4} & \textcolor{unusable}{83.5} & \textcolor{unusable}{83.1} & \textcolor{unusable}{94.7} & \textcolor{unusable}{92.7} & \textcolor{unusable}{92.9} & \textcolor{unusable}{95.4} \\
        STHN & \textcolor{unusable}{11.3} & \textcolor{unusable}{174.2} & \textcolor{unusable}{145.7} & \textcolor{unusable}{16.8} & \textcolor{unusable}{227.4} & \textcolor{unusable}{255.8} & \textcolor{unusable}{127.2} & \textcolor{unusable}{84.7} & \textcolor{unusable}{83.6} & \textcolor{unusable}{52.4} & \textcolor{unusable}{94.2} & \textcolor{unusable}{95.9} & \textcolor{unusable}{50.8} & \textcolor{unusable}{96.0} & \textcolor{unusable}{96.7} & \textcolor{unusable}{95.5} & \textcolor{unusable}{91.6} & \textcolor{unusable}{92.1} \\
        UASTHN & \textcolor{unusable}{8.8} & \textcolor{unusable}{17.5} & \textcolor{unusable}{20.8} & \textcolor{unusable}{8.4} & \textcolor{unusable}{11.2} & \textcolor{unusable}{26.1} & \textcolor{unusable}{77.1} & \textcolor{unusable}{137.2} & \textcolor{unusable}{87.9} & \textcolor{unusable}{52.3} & \textcolor{unusable}{53.1} & \textcolor{unusable}{53.6} & \textcolor{unusable}{51.4} & \textcolor{unusable}{51.2} & \textcolor{unusable}{52.4} & \textcolor{unusable}{90.3} & \textcolor{unusable}{90.5} & \textcolor{unusable}{90.9} \\
        RotSTHN, $K=1$ & \textbf{5.5} & \textbf{6.0} & \textbf{8.3} & 5.8 & 6.6 & 9.4 & \textcolor{unusable}{144.4} & \textcolor{unusable}{202.3$^\dagger$} & \textcolor{unusable}{105.6} & 3.8 & 3.8 & 3.9 & 8.9 & 8.8 & 9.1 & \textcolor{unusable}{61.9} & \textcolor{unusable}{54.1} & \textcolor{unusable}{62.3} \\
        RotSTHN, $K=4$ & \textbf{5.5} & 6.1 & 8.5 & \textbf{5.7} & \textbf{6.3} & \textbf{9.2} & \textbf{5.7} & \textbf{6.4} & \textbf{9.0} & 5.4 & 5.8 & 5.7 & 10.8 & 11.1 & 10.7 & 10.5 & 10.1 & 10.8 \\
        \multicolumn{19}{@{}l}{\nog{\quad\textit{without the innovation gate}}} \\
        \nog{\quad UASTHN} & \nog{525.7$^\dagger$} & \nog{531.5$^\dagger$} & \nog{533.1$^\dagger$} & \nog{529.2$^\dagger$} & \nog{663.3$^\dagger$} & \nog{588.6$^\dagger$} & \nog{534.6$^\dagger$} & \nog{533.2$^\dagger$} & \nog{547.0$^\dagger$} & \nog{3.9} & \nog{0.9} & \nog{3.0} & \nog{0.2} & \nog{0.3} & \nog{3.9} & \nog{0.2} & \nog{3.2} & \nog{2.5} \\
        \nog{\quad RotSTHN, $K=1$} & \nog{7.6} & \nog{8.4} & \nog{10.1} & \nog{10.4} & \nog{9.9} & \nog{12.5} & \nog{288.2$^\dagger$} & \nog{260.9$^\dagger$} & \nog{554.9$^\dagger$} & \nog{3.1} & \nog{2.9} & \nog{2.9} & \nog{6.8} & \nog{6.4} & \nog{6.6} & \nog{15.9} & \nog{22.5} & \nog{5.3} \\
        \nog{\quad RotSTHN, $K=4$} & \nog{7.7} & \nog{8.4} & \nog{12.1} & \nog{10.9} & \nog{11.7} & \nog{13.5} & \nog{11.0} & \nog{12.0} & \nog{13.5} & \nog{3.6} & \nog{3.7} & \nog{3.1} & \nog{7.0} & \nog{6.5} & \nog{6.4} & \nog{6.2} & \nog{6.4} & \nog{6.6} \\
        \midrule
        \multicolumn{19}{@{}l}{\textit{A3 (stitched): Coin612, grayscale stitched basemap, $1873$ frames, odometry alone $22.8$ / $68.4$~m at $1$ / $3\%$ drift}} \\
        IHN & \textcolor{unusable}{171.6} & \textcolor{unusable}{201.7} & \textcolor{unusable}{118.5} & \textcolor{unusable}{137.4} & \textcolor{unusable}{129.8} & \textcolor{unusable}{135.4} & \textcolor{unusable}{107.1} & \textcolor{unusable}{85.9} & \textcolor{unusable}{134.1} & \textcolor{unusable}{91.9} & \textcolor{unusable}{92.8} & \textcolor{unusable}{94.0} & \textcolor{unusable}{93.3} & \textcolor{unusable}{91.9} & \textcolor{unusable}{93.3} & \textcolor{unusable}{94.3} & \textcolor{unusable}{93.6} & \textcolor{unusable}{94.8} \\
        STHN & \textcolor{unusable}{13.4} & \textcolor{unusable}{17.9} & \textcolor{unusable}{81.9} & \textcolor{unusable}{22.7} & \textcolor{unusable}{27.6} & \textcolor{unusable}{106.1} & \textcolor{unusable}{71.2} & \textcolor{unusable}{78.5} & \textcolor{unusable}{101.7} & \textcolor{unusable}{86.2} & \textcolor{unusable}{86.5} & \textcolor{unusable}{94.0} & \textcolor{unusable}{87.6} & \textcolor{unusable}{86.8} & \textcolor{unusable}{93.3} & \textcolor{unusable}{94.6} & \textcolor{unusable}{93.8} & \textcolor{unusable}{93.1} \\
        UASTHN & \textcolor{unusable}{18.5} & \textcolor{unusable}{30.2} & \textcolor{unusable}{93.5} & \textcolor{unusable}{19.5} & \textcolor{unusable}{25.5} & \textcolor{unusable}{90.2} & \textcolor{unusable}{24.9} & \textcolor{unusable}{36.6} & \textcolor{unusable}{77.0} & \textcolor{unusable}{94.3} & \textcolor{unusable}{94.0} & \textcolor{unusable}{95.7} & \textcolor{unusable}{93.4} & \textcolor{unusable}{93.7} & \textcolor{unusable}{96.0} & \textcolor{unusable}{95.8} & \textcolor{unusable}{95.8} & \textcolor{unusable}{96.5} \\
        RotSTHN, $K=1$ & \textbf{7.0} & \textbf{8.5} & \textbf{15.1} & \textbf{7.3} & \textbf{8.9} & \textbf{17.4} & \textcolor{unusable}{47.4} & \textcolor{unusable}{52.2} & \textcolor{unusable}{54.9} & 20.6 & 19.4 & 20.1 & 33.4 & 33.5 & 33.0 & \textcolor{unusable}{55.8} & \textcolor{unusable}{55.2} & \textcolor{unusable}{55.7} \\
        RotSTHN, $K=4$ & 7.4 & 10.5 & 19.2 & 8.1 & 10.5 & 23.4 & \textbf{7.8} & \textbf{9.3} & \textbf{19.7} & 31.9 & 33.6 & 33.0 & 45.8 & 46.1 & 47.3 & 42.0 & 41.1 & 41.0 \\
        \midrule
        \multicolumn{19}{@{}l}{\textit{C1: Boson+, RGB basemap, $1687$ frames, odometry alone $92.8$ / $278.5$~m at $1$ / $3\%$ drift}} \\
        IHN & \textcolor{unusable}{73.2} & \textcolor{unusable}{243.9} & \textcolor{unusable}{289.1$^\dagger$} & \textcolor{unusable}{68.0} & \textcolor{unusable}{163.6} & \textcolor{unusable}{323.9$^\dagger$} & \textcolor{unusable}{98.7} & \textcolor{unusable}{117.3} & \textcolor{unusable}{192.5} & \textcolor{unusable}{52.3} & \textcolor{unusable}{70.4} & \textcolor{unusable}{66.4} & \textcolor{unusable}{63.0} & \textcolor{unusable}{69.2} & \textcolor{unusable}{56.4} & \textcolor{unusable}{65.2} & \textcolor{unusable}{65.5} & \textcolor{unusable}{65.6} \\
        STHN & \textbf{13.1} & \textbf{11.0} & \textcolor{unusable}{295.6$^\dagger$} & 14.3 & 12.2 & \textcolor{unusable}{298.7$^\dagger$} & \textcolor{unusable}{43.2} & \textcolor{unusable}{22.9} & \textcolor{unusable}{285.7$^\dagger$} & 5.5 & 7.4 & \textcolor{unusable}{74.9} & 7.1 & 9.2 & \textcolor{unusable}{74.2} & \textcolor{unusable}{64.7} & \textcolor{unusable}{55.7} & \textcolor{unusable}{77.4} \\
        UASTHN & 14.0 & 11.6 & \textbf{13.4} & \textbf{14.2} & \textbf{11.8} & \textbf{13.2} & 37.7 & 31.6 & 70.7 & 4.1 & 4.1 & 6.7 & 4.8 & 5.6 & 7.1 & 46.4 & 46.9 & 47.8 \\
        RotSTHN, $K=1$ & 14.0 & 11.6 & 14.1 & 14.9 & 12.4 & 14.2 & 21.9 & 32.7 & 69.3 & 4.0 & 4.0 & 7.2 & 7.4 & 7.4 & 9.2 & 48.7 & 48.2 & 50.0 \\
        RotSTHN, $K=4$ & 14.0 & 11.6 & 14.3 & \textbf{14.2} & \textbf{11.8} & 13.5 & \textbf{13.8} & \textbf{11.3} & \textbf{13.8} & 5.2 & 5.5 & 8.5 & 7.1 & 7.5 & 8.8 & 5.9 & 6.5 & 8.2 \\
        \multicolumn{19}{@{}l}{\nog{\quad\textit{without the innovation gate}}} \\
        \nog{\quad UASTHN} & \nog{14.7} & \nog{12.0} & \nog{12.6} & \nog{15.1} & \nog{12.6} & \nog{12.7} & \nog{361.8$^\dagger$} & \nog{356.4$^\dagger$} & \nog{431.2$^\dagger$} & \nog{1.2} & \nog{1.7} & \nog{1.5} & \nog{1.6} & \nog{2.0} & \nog{2.1} & \nog{11.3} & \nog{16.8} & \nog{10.0} \\
        \nog{\quad RotSTHN, $K=1$} & \nog{13.7} & \nog{11.3} & \nog{12.4} & \nog{14.5} & \nog{12.0} & \nog{12.5} & \nog{350.6$^\dagger$} & \nog{105.8} & \nog{385.4$^\dagger$} & \nog{1.8} & \nog{1.9} & \nog{2.0} & \nog{5.5} & \nog{5.4} & \nog{4.9} & \nog{16.6} & \nog{34.4} & \nog{20.2} \\
        \nog{\quad RotSTHN, $K=4$} & \nog{13.7} & \nog{11.6} & \nog{13.2} & \nog{13.9} & \nog{11.8} & \nog{12.6} & \nog{13.8} & \nog{11.8} & \nog{12.4} & \nog{2.3} & \nog{2.0} & \nog{2.1} & \nog{4.1} & \nog{4.0} & \nog{4.0} & \nog{3.2} & \nog{3.4} & \nog{3.0} \\
        \midrule
        \multicolumn{19}{@{}l}{\textit{B3 (night): Boson+, RGB basemap, $4141$ frames, odometry alone $34.0$ / $101.9$~m at $1$ / $3\%$ drift}} \\
        IHN & 29.1 & 22.7 & 27.4 & 391.1$^\dagger$ & 395.5$^\dagger$ & 402.6$^\dagger$ & 367.0$^\dagger$ & \textcolor{unusable}{342.4$^\dagger$} & 386.8$^\dagger$ & 17.4 & 11.0 & 16.3 & 31.3 & 31.1 & 41.1 & 47.0 & \textcolor{unusable}{56.3} & 48.8 \\
        STHN & \textbf{14.3} & \textbf{13.9} & \textbf{13.8} & 15.0 & 14.7 & 14.7 & \textcolor{unusable}{68.9} & \textcolor{unusable}{83.2} & \textcolor{unusable}{96.0} & 0.2 & 0.2 & 0.2 & 0.6 & 0.5 & 0.5 & \textcolor{unusable}{60.5} & \textcolor{unusable}{68.4} & \textcolor{unusable}{69.7} \\
        UASTHN & 14.5 & 14.1 & 13.9 & \textbf{14.5} & \textbf{14.1} & \textbf{14.0} & 198.3$^\dagger$ & 222.5$^\dagger$ & 186.1$^\dagger$ & 0.2 & 0.2 & 0.2 & 0.5 & 0.3 & 0.4 & 45.0 & 42.4 & 48.2 \\
        RotSTHN, $K=1$ & 14.7 & 14.3 & 14.0 & 15.1 & 14.8 & 14.6 & \textcolor{unusable}{44.9} & \textcolor{unusable}{37.2} & \textcolor{unusable}{50.8} & 0.2 & 0.2 & 0.2 & 0.2 & 0.2 & 0.2 & \textcolor{unusable}{58.6} & \textcolor{unusable}{57.8} & \textcolor{unusable}{58.1} \\
        RotSTHN, $K=4$ & 14.7 & 14.3 & 14.0 & 14.9 & 14.6 & 14.4 & \textbf{14.6} & \textbf{14.3} & \textbf{14.1} & 0.2 & 0.2 & 0.2 & 0.2 & 0.2 & 0.2 & 0.3 & 0.3 & 0.2 \\
        \bottomrule
    \end{tabular}
    \vspace{-10pt}
\end{table*}

In summary, the $\pm45^\circ$ RotSTHN is on par with or slightly better than the baselines on most satellite basemaps, more accurate on A3 and A4, and far more accurate on the stitched maps. Trained for $\pm90^\circ$ and $\pm180^\circ$, it is more accurate than UASTHN in $38$ of the $40$ columns, by up to $296.0$~m. At $\pm45^\circ$, RotSTHN rejects no more frames than at $\pm90^\circ$ or $\pm180^\circ$ in all $20$ combinations of sequence and basemap input, so the heading search builds on the $\pm45^\circ$ model.

\subsection{Ablation Study}\label{sec:ablation}
The ablations of this section replay A1 (stitched), the development sequence, in open loop. Each variant is trained with one seed and sees one heading-error walk. Errors are reported without and with the uncertainty gate (w/o and w/ UG), each model with its own threshold.
\subsubsection{Components at \texorpdfstring{$\pm45^\circ$}{+/-45 deg}}\label{sec:abl_modules}
\begin{figure*}[!t]
    \centering
    \includegraphics[width=0.9\linewidth]{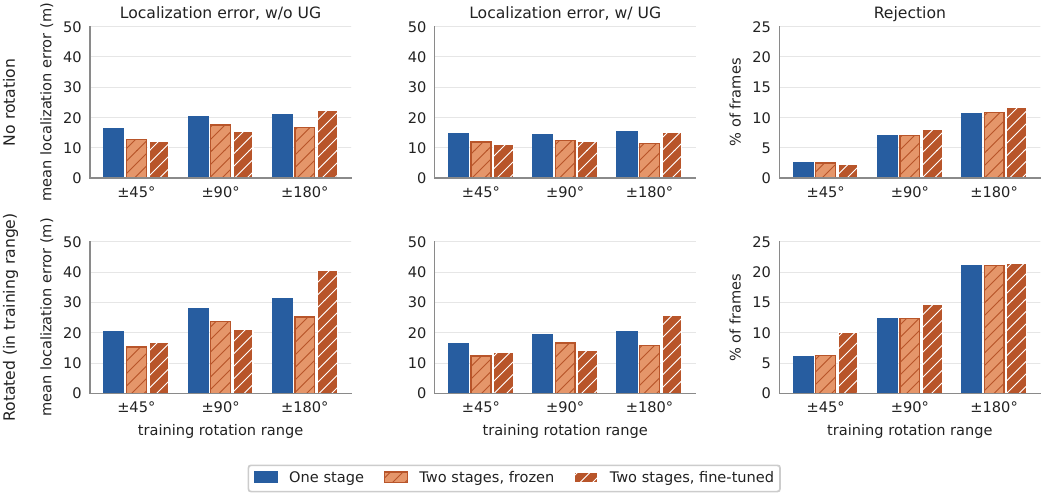}
    \vspace{-8pt}
    \caption{\textbf{Two-stage refinement across training ranges} on A1 (stitched): mean localization error before offset correction over all matched frames (w/o UG) and over accepted frames (w/ UG), and rejection rate, without rotation (top) and with heading error injected within the training range (bottom). One stage: stage~1 alone. Frozen / fine-tuned: stage~1 kept fixed / trained further alongside the fine stage.}
    \label{fig:abl_range}
\end{figure*}

Figure~\ref{fig:abl_45} changes one component of the baseline at a time, all trained at $\pm45^\circ$. Every variant recovers the heading to within a few degrees but differs in the position error. Sharing one backbone between the modalities is the most harmful change without rotation, while $1/4$- or $1/16$-resolution features, narrower or shallower backbones, and more coarse iterations all raise the rotated error without UG. The baseline is thus best both without and with rotation, so RotSTHN keeps separate backbones (widths 64/128/128, depths 2/4/4), $1/8$-resolution features, and two iterations. Because each variant requires its own training run and the ablation only studies its gain over the baseline, we run these component ablations at $\pm45^\circ$ only, the training range of the model that the heading search builds on. The $\pm90^\circ$ and $\pm180^\circ$ models, which only show the cost of wider ranges, keep this configuration, so that comparing them changes only the range, and the curriculum and the fine stage, which are more affected by the range, are ablated at all three training ranges (Figs.~\ref{fig:abl_onestage} and~\ref{fig:abl_range}).

\subsubsection{Rotation Curriculum}\label{sec:abl_curriculum}
\begin{figure}[!t]
    \centering
    \includegraphics[width=0.82\linewidth]{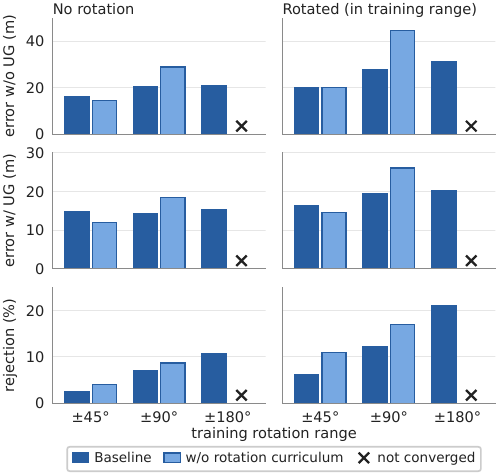}\vspace{-10pt}
    \caption{\textbf{Rotation curriculum across training ranges} on A1 (stitched), one stage: mean localization error before offset correction over all matched frames (w/o UG, top) and over accepted frames (w/ UG, middle), and rejection rate (bottom), without rotation (left) and with heading error injected within the training range (right). Baseline: the one-stage RotSTHN. Without rotation curriculum: full training range from the first step. $\times$: not converged.}
    \vspace{-15pt}
    \label{fig:abl_onestage}
\end{figure}

In Fig.~\ref{fig:abl_onestage}, without the curriculum, i.e., on the full range from the first step, training nearly doubles the rotated rejection at $\pm45^\circ$ ($11.0\%$ vs.\ $6.1\%$) at a similar rotated error without UG ($20.1$ vs.\ $20.3$~m), raises this error at $\pm90^\circ$ ($44.8$ vs.\ $28.0$~m) and does not converge at $\pm180^\circ$ ($\times$): the network predicts the crop center, which by error alone ($15.1$~m) would look like the best $\pm180^\circ$ model. All test-time crops agree on this output, so its calibrated threshold is zero and its gate rejects $99.96\%$ of the frames. The calibration on foggy frames thus exposes the collapse.

\begin{figure*}[!t]
    \centering
    \includegraphics[width=0.9\linewidth]{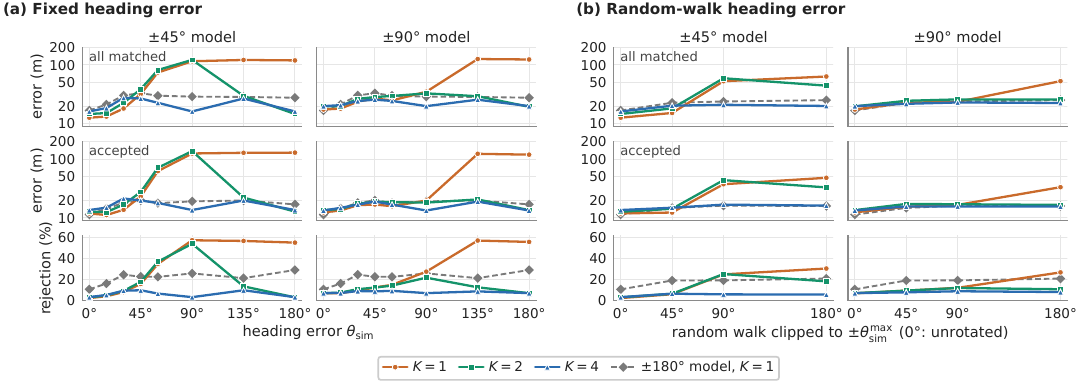}\vspace{-10pt}
    \caption{\textbf{Heading error beyond the training range, with and without heading search.} Two-stage RotSTHN with stage~1 frozen, trained at $\pm45^\circ$ and $\pm90^\circ$, each with $K=1$, $2$ and $4$ candidate headings ($K=1$: no search), and the model trained at $\pm180^\circ$ ($K=1$) for reference. A1 (stitched), open-loop replay. (a)~The whole replay is rotated by a constant $\theta_\mathrm{sim}$. (b)~$\theta_\mathrm{sim}$ follows a random walk clipped to $\pm\theta^{\max}_\mathrm{sim}$. Top: mean localization error before offset correction over all matched frames (w/o UG). Middle: over accepted frames, both on a log scale. Bottom: rejection rate.
    }
    \vspace{-10pt}
    \label{fig:rot_search}
\end{figure*}

\subsubsection{Two-Stage Refinement}\label{sec:abl_stages}
Figure~\ref{fig:abl_range} adds the fine stage. With stage~1 frozen, the uncertainty and its threshold are those of stage~1, so the rejection is essentially unchanged, and the fine stage lowers every position error at every range (at $\pm45^\circ$, rotated, from $20.3$ to $15.3$~m without UG). Fine-tuning stage~1 alongside the fine stage is not better throughout: at $\pm45^\circ$ it is worse in every rotated column ($10.1\%$ vs.\ $6.2\%$ rejection), at $\pm180^\circ$ clearly worse ($40.6$ vs.\ $25.2$~m rotated without UG), and at $\pm90^\circ$ it trades a lower error for more rejection. A wider training range costs accuracy on unrotated input without UG, 
and at $\pm180^\circ$, $3.7\%$ of the accepted unrotated frames are more than $90^\circ$ off, which neither two-stage variant removes.

We keep stage~1 frozen at every range: the accept decisions then belong to stage~1 alone, one training recipe serves all ranges, and training the fine stage is $2.4$ times faster. Fine-tuning retrains the network the uncertainty comes from and changes its threshold, and at $\pm90^\circ$ the retrained uncertainty separates foggy from clear frames less well on both calibration flights (AUC $0.93$ vs.\ $0.94$ and $0.92$ vs.\ $0.95$).

\subsubsection{Training vs.\ Test Rotation and Heading Search}\label{sec:abl_search}
Figure~\ref{fig:rot_search}b crosses the training rotation range with the test rotation. Without search ($K=1$), the model trained for the test range has the lowest error over all matched frames, but its rejection grows with the range. Beyond its training range a model fails: trained at $\pm45^\circ$ and tested at $\pm180^\circ$, it stops following rotations beyond about $60^\circ$, and the uncertainty gate rejects only part of these failures.

\begin{figure*}[!t]
    \centering
    \includegraphics[width=0.85\linewidth]{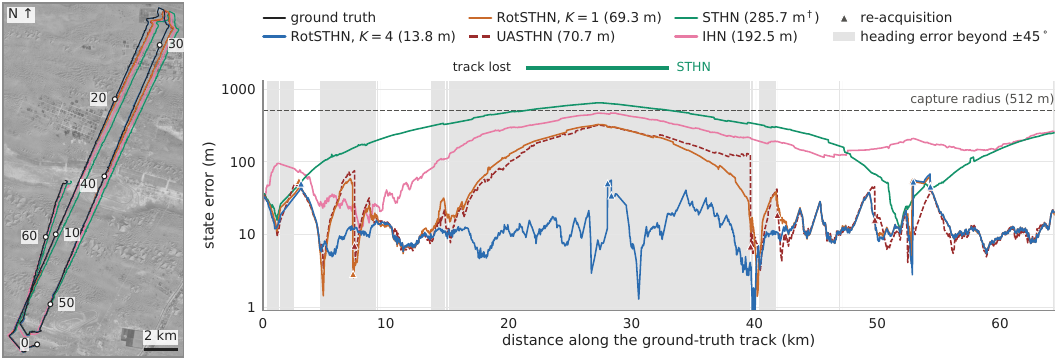}\vspace{-3pt}
    \caption{\textbf{Closed-loop replay on C1} at $\pm180^\circ$ heading error with $3\%$ odometry drift, all methods trained at $\pm45^\circ$. Legend: mean state error, $^\dagger$: track lost. Left: ground truth and estimates, with the distance along the ground-truth track (km). Right: state error over that distance, shaded where the heading error lies beyond $\pm45^\circ$ (for STHN only until it loses the track).}
    \label{fig:closed_replay}
    \vspace{-10pt}
\end{figure*}

\begin{figure*}[!t]
    \centering
    \includegraphics[width=0.85\linewidth]{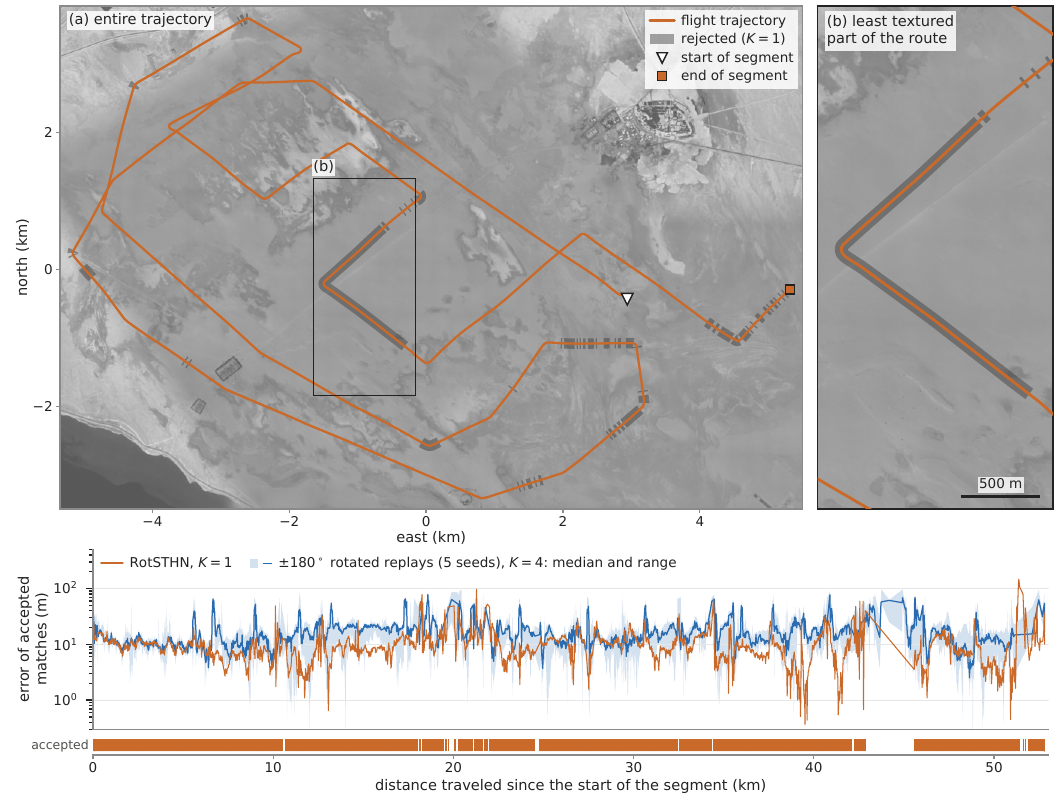}\vspace{-13pt}
    \caption{\textbf{Closed-loop simulator evaluation}. (a)~Flight trajectory over the stitched basemap, from the start of the GNSS-denied segment (triangle) to its end (square). (b)~Least textured part of the route. Shaded: where the matches of RotSTHN ($K=1$) are rejected, including the intervals in which the filter uses no match. Bottom: error of the accepted matches (log scale) with $K=1$ (orange) and of the five replays with $K=4$ and heading errors up to $\pm180^\circ$ (blue: median and range per query accepted in at least three replays). The strip marks the accepted matches with $K=1$ at the positions of their images.}
    \label{fig:sim}
    \vspace{-15pt}
\end{figure*}

Heading search ($K>1$) replaces this failure with a choice among $K$ rotated crops and works when the nearest candidate lies within the training range. With $K=4$, the $\pm45^\circ$ model stays at $20.1$--$21.0$~m without UG and $5.8$--$6.7\%$ rejection at every test range, against $63.6$~m and $30.6\%$ without search at $\pm180^\circ$. Compared to the $\pm180^\circ$-trained model without search ($25.2$~m without UG), it rejects fewer frames at a similar error on accepted frames ($16.2$ vs.\ $15.9$~m).

Figure~\ref{fig:rot_search}a confirms this rule with a fixed heading error: a model fails exactly when the nearest candidate is farther than its training range (e.g., the $\pm45^\circ$ model with $K=1$ is $62.4$~m off on accepted frames at $60^\circ$). With $K=4$ the $\pm45^\circ$ model stays at $13.6$--$21.4$~m on accepted frames and $3.4$--$9.9\%$ rejection at every angle, the lowest rejection of the three fewest-candidate configurations that cover the full circle ($\pm45^\circ$ with $K=4$, $\pm90^\circ$ with $K=2$, $\pm180^\circ$ with $K=1$).

In summary, each component of the baseline lowers the rotated error, the curriculum enables wider training ranges, and the frozen fine stage lowers every error. Beyond the training range, the heading search keeps error and rejection low.

\begin{table*}[t]
    \centering
    \newcommand{\nog}[1]{\textcolor{black!60}{#1}}%
    \caption{\textbf{Innovation gate radius} (Appendix~\ref{sec:appendix_gate}) in the closed-loop replay of A1 (stitched) with RotSTHN ($\pm45^\circ$, $K=4$), columns as in Table~\ref{tab:closed_replay}. $R_{\mathrm{gate}}$: steady-state radius of the innovation gate, $47$~m by default. No run loses the track. Bold: lowest state error per column, gray excluded. \nog{Gray}: without the innovation gate.}
    \label{tab:gate_radius}%
    \scriptsize\setlength{\tabcolsep}{3.5pt}
    \begin{tabular}{@{}l *{9}{r} @{\hspace{8pt}} *{9}{r}@{}}
        \toprule
         & \multicolumn{9}{c}{State error (m)} & \multicolumn{9}{c}{Rej (\%)} \\
        \cmidrule(lr){2-10} \cmidrule(l){11-19}
        Test & \multicolumn{3}{c}{None} & \multicolumn{3}{c}{$\pm45^\circ$} & \multicolumn{3}{c}{$\pm180^\circ$} & \multicolumn{3}{c}{None} & \multicolumn{3}{c}{$\pm45^\circ$} & \multicolumn{3}{c}{$\pm180^\circ$} \\
        \cmidrule(lr){2-4} \cmidrule(lr){5-7} \cmidrule(lr){8-10} \cmidrule(lr){11-13} \cmidrule(lr){14-16} \cmidrule(lr){17-19}
        Drift & $0\%$ & $1\%$ & $3\%$ & $0\%$ & $1\%$ & $3\%$ & $0\%$ & $1\%$ & $3\%$ & $0\%$ & $1\%$ & $3\%$ & $0\%$ & $1\%$ & $3\%$ & $0\%$ & $1\%$ & $3\%$ \\
        \midrule
        $R_{\mathrm{gate}} = 47$~m & \textbf{5.5} & \textbf{6.1} & \textbf{8.5} & \textbf{5.7} & \textbf{6.3} & 9.2 & \textbf{5.7} & \textbf{6.4} & \textbf{9.0} & 5.4 & 5.8 & 5.7 & 10.8 & 11.1 & 10.7 & 10.5 & 10.1 & 10.8 \\
        $75$~m & 5.8 & \textbf{6.1} & 8.6 & 5.9 & 6.9 & 9.2 & 6.1 & 6.5 & 9.4 & 5.1 & 5.3 & 5.1 & 10.4 & 10.2 & 9.7 & 9.6 & 9.7 & 10.0 \\
        $100$~m & 6.1 & 6.2 & \textbf{8.5} & 6.3 & 7.3 & \textbf{8.9} & 6.5 & 6.7 & 9.2 & 4.5 & 4.7 & 4.4 & 9.7 & 9.4 & 9.5 & 8.9 & 9.0 & 9.4 \\
        $200$~m & 8.0 & 7.4 & 9.3 & 8.4 & 8.5 & 10.1 & 8.0 & 8.5 & 11.1 & 4.6 & 4.4 & 4.0 & 8.1 & 8.1 & 8.0 & 7.6 & 7.9 & 7.8 \\
        \midrule
        \nog{without the gate} & \nog{7.7} & \nog{8.4} & \nog{12.1} & \nog{10.9} & \nog{11.7} & \nog{13.5} & \nog{11.0} & \nog{12.0} & \nog{13.5} & \nog{3.6} & \nog{3.7} & \nog{3.1} & \nog{7.0} & \nog{6.5} & \nog{6.4} & \nog{6.2} & \nog{6.4} & \nog{6.6} \\
        \bottomrule
    \end{tabular}
    \vspace{-10pt}
\end{table*}

\subsection{Closed-Loop Replay}\label{sec:replay}

Table~\ref{tab:closed_replay} reports the closed-loop replay. RotSTHN uses the $\pm45^\circ$ model, as with $K=4$ it rejects fewer frames than the $\pm90^\circ$ and $\pm180^\circ$ models at every test range (Fig.~\ref{fig:rot_search}b). RotSTHN trained at $\pm45^\circ$ with $K=4$ is the only method that never loses the track: UASTHN loses it on B3 at $\pm180^\circ$, with a mean state error of up to $222.5$~m, whereas $K=4$ stays at $5.5$--$23.4$~m in every run, within $4.2$~m of its runs without heading error and, with drift, $54$--$95\%$ below the error of the odometry alone. At $\pm180^\circ$, its mean state error is $51$--$93\%$ lower than the one obtained with the best existing method in each run. It rejects $0.2$--$11.1\%$ of the frames, except on the low-contrast A3 (stitched) (up to $47.3\%$). By contrast, $49$ of the $96$ runs with drift of the other methods are worse than the odometry alone or lose the track. With $K=1$, RotSTHN is as accurate up to $\pm45^\circ$ but reaches $21.9$--$202.3$~m at $\pm180^\circ$ and loses the track once.

Figure~\ref{fig:closed_replay} shows on C1 at $\pm180^\circ$ with $3\%$ drift how the innovation gate can reject correct matches: while the heading error lies beyond $\pm45^\circ$, the matches of UASTHN that pass its uncertainty gate are mostly wrong, and its estimate drifts up to $321$~m off. When its matches return to the true position, its prediction is still $126$~m off, beyond the gate radius, widened to about $50$~m, so the gate rejects them until re-acquisition moves the estimate to $6.9$~m from the truth. STHN, which cannot re-acquire, loses the track. Without the innovation gate (gray), $17$ instead of $1$ of the $54$ runs lose the track at every test rotation. Even with $K=4$, whose mean error changes by at most $5.7$~m, the state error reaches $187.2$~m on A1 (stitched).

Per sequence, the baselines fail where their open-loop matches fail. On the two stitched maps, where they are $61.0$--$199.6$~m off in open loop, STHN and UASTHN reject $50.8$--$96.7\%$ of frames up to $\pm45^\circ$ and $90.3$--$95.5\%$ at $\pm180^\circ$ on A1, and $86.2$--$96.5\%$ on A3, where with drift all but one of their runs are worse than the odometry alone. On A1, the few matches STHN accepts pull it $145.7$--$255.8$~m off with drift and heading errors up to $\pm45^\circ$, and IHN stays over $20$~m off.

On C1 and B3, STHN, UASTHN and RotSTHN stay at $11.0$--$15.1$~m up to $\pm45^\circ$, except STHN on C1 with $3\%$ drift, which loses track. IHN loses it on B3 under heading error and twice on C1. At $\pm180^\circ$, only $K=4$ stays there ($11.3$--$14.6$~m, against $21.9$--$192.5$~m for the others that keep track).

\subsection{Closed-Loop Simulator Evaluation}\label{sec:closed_loop}
Figure~\ref{fig:sim} shows the performance of RotSTHN ($\pm45^\circ$, $K=1$) in the flight simulator, the same model as in the closed-loop replays. Over the $52.8$~km, $2044$ of its $2196$ matches ($93.1\%$) were accepted, and nearly all others ($147$ of $152$) failed the uncertainty or the innovation gate. The accepted matches have a mean error of $10.1$~m (median $8.9$~m), the rejected ones a median of $71.5$~m. The rejections cluster in a few stretches (shaded in Fig.~\ref{fig:sim}a), such as its least textured part, where the basemap has almost no pattern (Fig.~\ref{fig:sim}b).

In the five replays with $K=4$ and heading errors up to $\pm180^\circ$, the accepted matches have a mean error of $14.1$--$18.2$~m (median $10.6$--$15.6$~m), and $13.0$--$15.3\%$ of the queries are not accepted. RotSTHN selects the correct candidate heading for $80$--$85\%$ of the matched queries. In each replay, the ground truth leaves the capture radius for at most four consecutive queries ($3$--$19$ of $2262$ queries).

\section{Conclusions}\label{sec:conclusions}
In this paper, we presented RotSTHN, a novel rotation-aware deep homography estimator for thermal geo-localization, together with RotTTA, a rotation-aware test-time augmentation strategy. The network and rotation curriculum of RotSTHN extend reliable matching in challenging regions from the $\pm15^\circ$ range of existing methods to $\pm45^\circ$ and make $\pm180^\circ$ training feasible. To cover larger heading errors without the cost of $\pm180^\circ$ training, RotTTA keeps the least uncertain of evenly spaced candidate headings. Under heading errors of up to $\pm180^\circ$, the $\pm45^\circ$ model with four candidates rejected fewer frames than a model trained for $\pm180^\circ$, at a similar error on accepted frames. The same uncertainty rejects unreliable matches against a threshold that RotTTA calibrates for each number of candidates, and a $\chi^2$ innovation test against the prediction of the navigation filter removes the remaining outliers. In closed-loop replays of four flights with two thermal cameras, including one at night, the system with four candidates never lost the track under these heading errors and odometry drift, and at $\pm180^\circ$ its mean state error was $51$--$93\%$ lower than that of the best existing method. The innovation gate with re-acquisition prevented most of the track losses of the uncertainty gate alone. In closed-loop simulation over $52.8$~km without GNSS, accepted matches had a mean error of $10.1$~m.

Several promising directions remain for future work. First, the matching information could be integrated with measurements from other onboard sensors within a multi-sensor navigation filter, potentially improving matching robustness and supporting fully autonomous navigation. Second, multimodal foundation models could enhance cross-modal matching robustness while reducing the need for extensive task-specific training data. Third, such models could also relax two assumptions underlying local matching: a known flight altitude and approximately planar terrain. Fourth, combining local and global matching~\cite{ye2025exploring, zhang2025georvlf} could eliminate the need for an initial position estimate and enable track recovery after localization is lost.

\appendices
\section{Uncertainty Thresholds}\label{sec:appendix_thresholds}
\begin{table}[t]
    \centering
    \caption{\textbf{Uncertainty thresholds $\sigma_t$} (px of the $256$~px network input). $K$: number of candidate headings. --: no such model or not used.}
    \label{tab:sigma_t}
    \footnotesize\setlength{\tabcolsep}{3.4pt}
    \begin{tabular}{@{}lc cccccc@{}}
        \toprule
        & & \multicolumn{6}{c}{$\theta^{\max}_{\mathrm{train}}$} \\
        \cmidrule(lr){3-8}
        Method & $K$ & $\pm5^\circ$ & $\pm15^\circ$ & $\pm30^\circ$ & $\pm45^\circ$ & $\pm90^\circ$ & $\pm180^\circ$ \\
        \midrule
        \multicolumn{8}{@{}l}{\textit{RGB input, calibrated on C1}} \\
        UASTHN~\cite{xiao2025uasthn} & 1 & 12.65 & 6.46 & 7.51 & 7.37 & 3.37 & 4.34 \\
        RotSTHN (ours) & 1 & -- & -- & -- & 3.26 & 3.28 & 2.86 \\
         & 4 & -- & -- & -- & 2.17 & -- & -- \\
        \midrule
        \multicolumn{8}{@{}l}{\textit{Grayscale input, calibrated on A1 (stitched)}} \\
        UASTHN~\cite{xiao2025uasthn} & 1 & 10.45 & 8.58 & 6.30 & 5.81 & 6.79 & 5.80 \\
         & 4 & -- & -- & -- & 3.03 & -- & -- \\
        RotSTHN (ours) & 1 & -- & -- & -- & 4.78 & 3.55 & 2.38 \\
         & 2 & -- & -- & -- & 3.71 & 2.78 & 1.40 \\
         & 4 & -- & -- & -- & 2.94 & 2.25 & 0.89 \\
        \bottomrule
    \end{tabular}
    \vspace{-10pt}
\end{table}
Table~\ref{tab:sigma_t} lists the threshold $\sigma_t$ of every model with an uncertainty gate, calibrated with the single-frame protocol. That of UASTHN with $K=4$ is used only in Fig.~\ref{fig:ue_study}.

\section{Innovation Gate Radius}\label{sec:appendix_gate}
The innovation gate accepts a match inside a disc around the filter prediction. While matches are fused, the disc has a radius $R_{\mathrm{gate}}$ of about $47$~m, and it widens while no match is fused and after a re-acquisition. We choose this radius on A1 (stitched): we replay RotSTHN ($\pm45^\circ$, $K=4$) in closed loop and raise the bound of Eq.~\eqref{eq:gate} so that $R_{\mathrm{gate}} = 75$, $100$ or $200$~m (Table~\ref{tab:gate_radius}). All radii see the same frames and heading errors, and no run loses the track. As with $\sigma_t$, this sequence is also tested in Table~\ref{tab:closed_replay}.

A wider gate rejects fewer frames but lets in more error. From $47$ to $100$~m, the mean state error over the nine runs grows slowly, from $6.9$ to $7.3$~m, while the rejection falls from $9.0$ to $7.7\%$. At $200$~m the error is higher in every run. Without the gate, the error is highest ($11.2$~m).

The matches that a wider gate no longer rejects are almost all wrong: over the nine runs, less than $1\%$ of the matches that the $47$~m gate rejects lie within $25$~m of the truth. The $47$~m gate is within $0.3$~m of the lowest error in every column of Table~\ref{tab:gate_radius}, so we keep the standard bound $\chi^{2}_{2,\,0.99} = 9.21$.

\section{Errors Before the Offset Correction}\label{sec:appendix_offset}
In Tables~\ref{tab:deploy_bosonplus} and~\ref{tab:deploy_coin612}, the offset correction, fitted on the $\pm45^\circ$ RotSTHN and applied to every method with the same input, lowers the error by up to $19.2$~m where the flight has a large persistent offset, but raises it by at most $1.3$~m where this offset is small or a method is far off anyway. The $\pm45^\circ$ RotSTHN is $6.4$--$43.9$~m off before the correction and $5.7$--$27.4$~m after it. The correction changes the most accurate $\pm45^\circ$ method in only $5$ of the $20$ combinations of sequence and basemap input, and in each, the two methods differ by at most $2.4$~m before it. Before the correction, UASTHN at $\pm180^\circ$ has $1.7$--$4.5$ times its $\pm45^\circ$ error, whereas RotSTHN at $\pm180^\circ$ is at most $1.8$~m worse than at $\pm45^\circ$, except on A3 (stitched) ($+8.9$~m).

\FloatBarrier
\makeatletter\if@firstcolumn\ifdim\pagetotal=\z@\global\@colroom\@colht\global\vsize\@colht\fi\fi\makeatother

\IEEEtriggercmd{\enlargethispage{4\baselineskip}}\IEEEtriggeratref{50}
\bibliographystyle{IEEEtran} %
\bibliography{mybib}

\end{document}